\pdfoutput=1  

\documentclass[10pt,twocolumn,letterpaper]{article}

\usepackage[pagenumbers]{cvpr}  

\usepackage{algorithm}
\usepackage{algpseudocode}
\usepackage{multirow}
\usepackage{colortbl}
\usepackage{pdflscape}
\usepackage{longtable}
\usepackage{fontawesome5}
\usepackage{xspace}
\usepackage{mathtools}
\newcommand{\lpsym}{\faSnowflake}
\newcommand{\ftsym}{\faFire}
\newcommand{\yes}{\textcolor{cvprblue}{\faCheck}}
\newcommand{\no}{\textcolor{gray}{\faTimes}}
\graphicspath{{assets/}}

\makeatletter
\renewcommand\paragraph{\@startsection{paragraph}{4}{\z@}{1.2ex \@plus .4ex \@minus .2ex}{-1em}{\normalfont\normalsize\bfseries}}
\makeatother

\newsavebox{\shrinkbox}
\newcommand{\ShrinkToFit}[1]{%
  \sbox{\shrinkbox}{#1}%
  \ifdim\wd\shrinkbox>\linewidth
    \resizebox{\linewidth}{!}{\usebox{\shrinkbox}}%
  \else
    \usebox{\shrinkbox}%
  \fi
}

\newcommand{\std}[1]{{\ensuremath{\scriptstyle\pm\,#1}}}

\graphicspath{{assets/}}

\newcommand{\tropix}{\textsc{TropiX}\xspace}

\newcommand{\lockc}[2]{\setcounter{#1}{\numexpr#2-1\relax}}
\AtBeginDocument{\addtocontents{toc}{\protect\setcounter{tocdepth}{-1}}}
\makeatletter
\newcommand{\suplabel}[3]{\@ifundefined{r@#1}{\global\@namedef{r@#1}{{#2}{1}{}{#3}{}}}{}}
\AtBeginDocument{%
\suplabel{alg:reliability_weight}{1}{algorithm.1}
\suplabel{fig:data_curve}{6}{figure.6}
\suplabel{fig:dataset_overview}{4}{figure.4}
\suplabel{fig:reliability_weight_map}{7}{figure.7}
\suplabel{fig:split_chips}{5}{figure.5}
\suplabel{fig:unlabeled_fraction}{8}{figure.8}
\suplabel{app:datasets}{B}{appendix.B}
\suplabel{app:loss_grid}{H}{appendix.H}
\suplabel{app:pseudo_gate}{J}{appendix.J}
\suplabel{app:recipe_ablations}{G}{appendix.G}
\suplabel{app:recipe_details}{E}{appendix.E}
\suplabel{app:ref_ablations}{I.2}{subsection.I.2}
\suplabel{app:related}{A}{appendix.A}
\suplabel{app:release}{B.2}{subsection.B.2}
\suplabel{app:signal}{D}{appendix.D}
\suplabel{app:species}{B.1}{subsection.B.1}
\suplabel{app:split}{C}{appendix.C}
\suplabel{sec:backbone_eval}{F.3}{subsection.F.3}
\suplabel{sec:bench_aggregation}{G.4}{subsection.G.4}
\suplabel{sec:bench_aug_strength}{G.3}{subsection.G.3}
\suplabel{sec:bench_augmentation}{G.1}{subsection.G.1}
\suplabel{sec:bench_block_depth}{G.7}{subsection.G.7}
\suplabel{sec:bench_mask_filtering}{G.6}{subsection.G.6}
\suplabel{sec:bench_tile_sampling}{G.5}{subsection.G.5}
\suplabel{sec:bench_tilescale}{G.2}{subsection.G.2}
\suplabel{sec:method}{I}{appendix.I}
\suplabel{sec:supp_implementation}{F}{appendix.F}
\suplabel{supp:backbone_table}{F.4}{subsection.F.4}
\suplabel{supp:batches}{F.1}{subsection.F.1}
\suplabel{supp:bench_hparams}{F.5}{subsection.F.5}
\suplabel{supp:compute}{F.6}{subsection.F.6}
\suplabel{supp:hparams}{F.2}{subsection.F.2}
\suplabel{app:data_curve}{12}{table.12}
\suplabel{tab:ablation_study}{22}{table.22}
\suplabel{tab:ask_curve}{12}{table.12}
\suplabel{tab:backbone-prescreen}{14}{table.14}
\suplabel{tab:bench_hparams}{16}{table.16}
\suplabel{tab:data_curve}{13}{table.13}
\suplabel{tab:directions}{8}{table.8}
\suplabel{tab:hparams}{15}{table.15}
\suplabel{tab:loss_grid}{19}{table.19}
\suplabel{tab:maskcoverage-classdrop}{18}{table.18}
\suplabel{tab:pseudo}{23}{table.23}
\suplabel{tab:recipe_ablations}{17}{table.17}
\suplabel{tab:species_bci}{10}{table.10}
\suplabel{tab:species_tbs}{11}{table.11}
\suplabel{tab:teacher_conf}{20}{table.20}
\suplabel{tab:tile_counts}{9}{table.9}
\suplabel{tab:unlabeled_fraction}{21}{table.21}
}
\makeatother

\definecolor{cvprblue}{rgb}{0.21,0.49,0.74}
\usepackage[pagebackref,breaklinks,colorlinks,allcolors=cvprblue]{hyperref}

\def\paperID{*****} 
\def\confName{CVPR}
\def\confYear{2027}

\title{\textsc{TropiX}: Benchmarking Cross-Scale Knowledge Distillation for Tropical Tree Species Classification}

\author{%
  Sulagna Saha$^{1,2}$ \quad Othmane Echchabi$^{1,2}$ \quad Hugo Baudchon$^{1,3}$ \quad Helene Muller-Landau$^{4}$\\
  Gonzalo Rivas-Torres$^{5}$ \quad Etienne Laliberté$^{3,1,4}$ \quad David Rolnick$^{1,2}$ \quad Arthur Ouaknine$^{1,2}$\\[0.3em]
  \footnotesize $^{1}$Mila -- Quebec AI Institute \quad $^{2}$McGill University \quad $^{3}$Université de Montréal\\
  \footnotesize $^{4}$Smithsonian Tropical Research Institute \quad $^{5}$Universidad San Francisco de Quito
}

\begin{document}
\maketitle
\begin{abstract}
Accurate mapping of tropical tree species is vital for monitoring biodiversity loss and guiding climate interventions. While drone imagery increasingly supports automated monitoring, widely available drones yield coarse-resolution images (crown-view), and annotations are long-tailed given high species diversity. Millimeter-resolution images (close-up) provide finer detail but cannot be collected at scale. Since foundation models such as DINOv3 excel at fine-grained species recognition, we ask whether their capacities on close-ups can be leveraged during training to classify species from crown-view images alone at deployment. We introduce \textsc{TropiX}, a benchmark for fine-grained species classification via cross-scale distillation, pairing spatially-aligned crown-view and close-up images, along with unlabeled cross-scale pairs, at two tropical sites (Panama, 65 species; Ecuador, 157 species). Under a unified protocol, we evaluate 22 teacher-based methods spanning labeled, unlabeled-set distillation and pseudo-labeling, and 13 teacher-free long-tailed baselines. 
We find that close-up distillation meaningfully improves crown-view classifiers, with long-tail classes remaining a key challenge. We propose a simple reweighting of unlabeled-set distillation based on teacher and student confidence, which matches or exceeds state-of-the-art methods, especially on tail classes. This knowledge transfer paves the way for more accurate large-scale forest monitoring.  We release ML-ready data, splits and code.

\end{abstract}

\section{Introduction}
\label{sec:intro}

\begin{figure}[!t]
  \centering
  \includegraphics[width=0.955\linewidth]{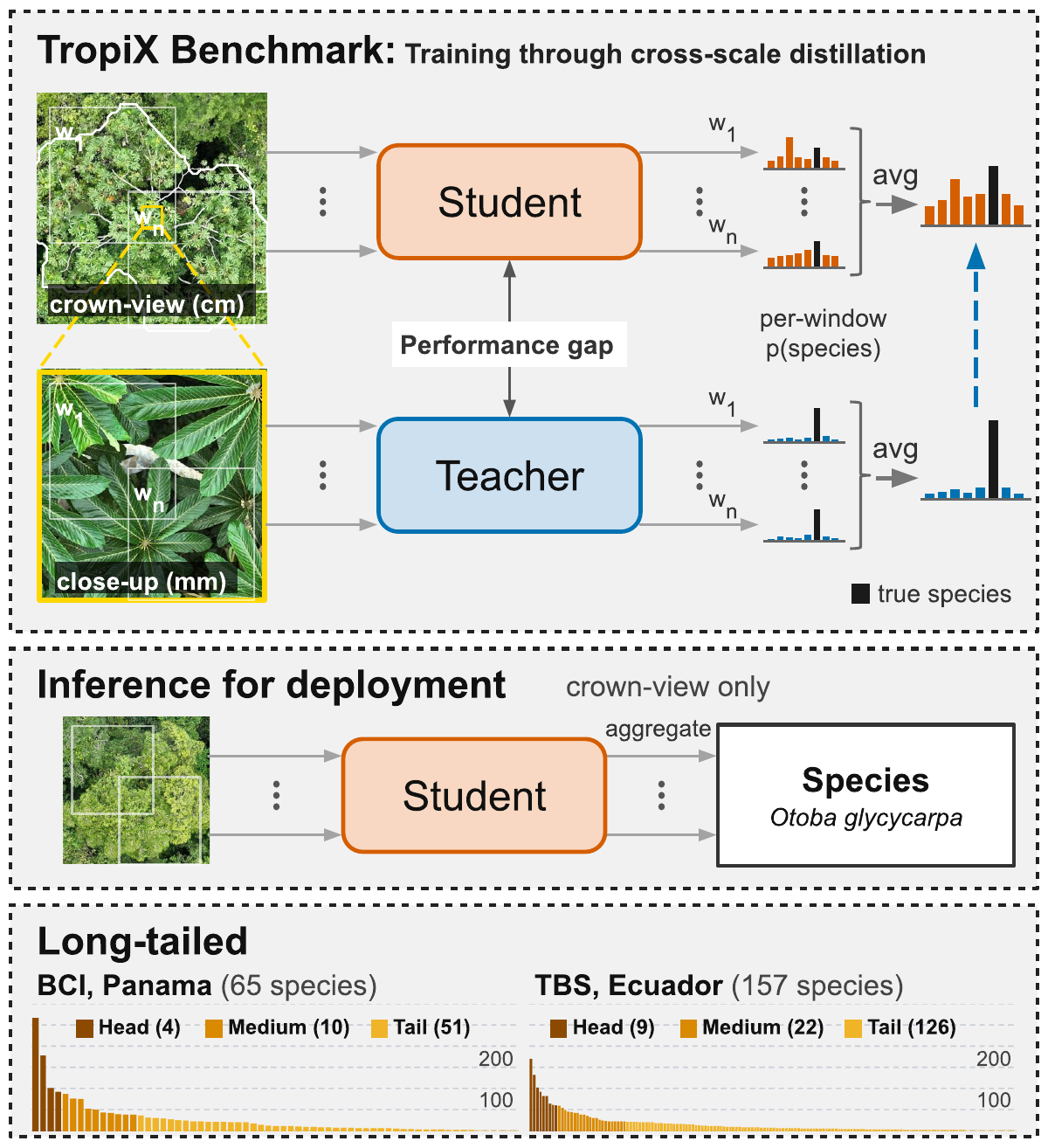}
  \caption{%
    \textbf{\tropix.} \emph{Training:} Close-up teacher (mm-level) distilled in a crown-view student (cm-level); each model averages per-window species probabilities over a crown ($w_1,\dots,w_n$: $n$ tiles over the crown). 
    \emph{Inference:} crown-view only. 
    \emph{Long-tailed:} crowns per species in the BCI and TBS datasets (num. species), 
    grouped into Head, Medium and Tail.
  }
  \label{fig:teaser}
\end{figure}

Tropical forests hold more than half of Earth's tree species while covering roughly a tenth of its land area~\citep{beech2017globaltreesearch}. 
Ground surveys identifying trees to the species level remain the most reliable source of biodiversity data but are slow, labor-intensive, and limited to physically accessible areas~\citep{FORESTPLOTSNET2021108849}.  By contrast, airborne drones can map roughly $1{,}000$ ha per day at centimeter (cm) resolution, yet this scale trades away the spatial resolution needed to separate canopy species~\citep{plants12213710, laliberte2026harpia}, 
as co-occurring tropical species are challenging to distinguish at this resolution for humans~\citep{esquivel2019compositional}, and only partially for vision foundation models~\citep{endres2026estimating}.
Tropical canopy trees also follow intrinsically long-tailed rank-abundance distributions (Figs.~\ref{fig:teaser} and~\ref{fig:dataset_overview})~\citep{hubbell2013tropical, pillay2024global, cooper2024consistent}.
Recent dual-camera drone workflows capture millimeter (mm)-level top-down close-ups detailed enough for expert species identification~\citep{laliberte2026harpia}, alongside traditional crown-view images.
Labeling still requires considerable expert effort, so most data remains unlabeled, and close-ups remain far less scalable than crown-view imagery, making them a learning aid rather than a means of large-scale acquisition.
This raises an opportunity: using high-resolution, partially labeled data to improve models ultimately deployed on lower-resolution imagery.

We therefore formulate tropical tree mapping as a \emph{cross-scale knowledge transfer} problem, where a teacher trained on mm-scale close-ups guides a student operating solely on cm-scale crown-view images at test time, leveraging vision foundation models \citep{simeoni2025dinov3, stevens2024bioclip, gu2026bioclip} on close-ups and distilling their knowledge to the coarse scale.
As the views are spatially nested without pixel correspondence and the close-up teacher is known to be more accurate \citep{saha2026representationgap, lefort2026cooperative}, distillation better suits our small paired dataset than contrastive alignment \citep{xiao2024seeing, oord2018representation} or masked autoencoding \citep{sastry2026prom3e, reed2022scale}, which rely on large-scale paired pretraining.
This setting is closest to Learning Using Privileged Information (LUPI)~\citep{vapnik2009new} and its unification with knowledge distillation~\citep{lopez2015unifying}, where a teacher accesses privileged inputs unavailable at deployment.
Unlike classical LUPI, where the privileged view dominates under balanced supervision, our close-ups (plant traits) and crown-view images (forest context) carry distinct signals, and our data distribution is fine-grained and long-tailed, reflecting common real-world patterns in biodiversity and beyond. Our main contributions are:
\begin{enumerate}[leftmargin=*, noitemsep, topsep=2pt, label=(\roman*)]
\item We introduce \tropix, a cross-scale distillation benchmark built from expert-labeled data in tropical forests of Panama and Ecuador.
\item We evaluate 22 teacher-based and 13 teacher-free methods on \tropix, and introduce \emph{reliability-weighted knowledge distillation}, combining teacher and student confidence when learning without labels.
\item We show that distillation from auxiliary close-ups improves crown-view tree identification, highlighting dual-camera acquisition as a cheap and effective pathway toward scalable environmental sensing.
\end{enumerate}

\section{Related Work}
\label{sec:related}

\paragraph{Tree species classification.}
Species identification is usually studied at a single scale, bounding the capacities of models. 
Fine-grained classification has been explored with high-resolution citizen science photographs \citep{garcin2021pl, stevens2024bioclip, gu2026bioclip, lefort2026cooperative}, whereas it has shown limitations on airborne or satellite imagery due to their resolution \citep{kattenborn2021review, schiefer2020mapping, teng2026bringing}.
Drone imagery has shown promise for classifying tropical tree species from cm-level imagery \citep{teng2026bringing, endres2026estimating}, but it remains challenging given the fine-grained, long-tailed nature of the task.

Spatially aligned drone close-ups and crown-views (Figs.~\ref{fig:teaser},~\ref{fig:split_chips}) could bridge 
this gap during training without requiring close-ups at inference, but remain underexplored due to lack of data.
%
Combining views has been explored in remote sensing \citep{matsuki2013fusion, reed2022scale, pissas2022multi, wang2024multi, zamani2026cscwd}, 
but assumes all views at inference or targets other downstream tasks.
%
Citizen science photographs have served as pseudo-labels for drone-based tree species segmentation \citep{soltani2022transfer, nasiri2025using}, but to our knowledge, no prior work distills knowledge across scales.

\paragraph{The challenge of long-tailed distributions.} 
In biodiversity identification and other contexts, common approaches for addressing long-tailed data include 
reweighting and re-sampling \citep{cui2019class, lin2017focal}, margin losses \citep{cao2019learning}, post hoc logit adjustment \citep{menon2021long} and balanced softmax (BSM) \citep{ren2020balanced, menon2021long}, weight balancing \citep{alshammari2022long} and balanced contrastive learning \citep{zhu2022balanced}. We consider all of these approaches in this work. Two other common approaches are not considered in this work: over-sampling by synthesis (SMOTE \citep{chawla2002smote}, M2m \citep{kim2020m2m}) and multi-expert models (RIDE \citep{wang2021long}), since the former cannot create plausible fine-grained tree crowns,  
and the latter produces multiple inference branches defeating cheap deployment.

\paragraph{Distilling knowledge with labels.}
Distillation transfers knowledge from a teacher to a student, within or across modalities.
Approaches include logit-level transfer (Vanilla KD \citep{hinton2015distilling}, DKD and TCKD \citep{zhao2022decoupled}, ZScoreKD \citep{sun2024logit}),  
logit-relation transfer (DIST \citep{huang2022knowledge}, LDRLD \citep{ldrld2025}, SKD \citep{jeong2026streamlined}),
and long-tail-aware transfer (LTKD \citep{kim2026distilling}, BKD \citep{zhang2023balanced}). 
Across modalities with complementary information, methods are representation-based (FitNets \citep{romero2015fitnets}, ReviewKD \citep{chen2021reviewkd}), relational (RKD \citep{park2019relational}, SPKD \citep{tung2019similarity}, CORAL \citep{sun2016deep}) or contrastive (CRD \citep{tian2020contrastive}).
We exclude shared-feature-space cross-modal methods \citep{gupta2016cross, huo2024c, xue2023modality}, as our scales hold distinct information; modality hallucination \citep{hoffman2016learning}, infeasible for rare species, class-activation-map variants (CAT-KD \citep{guo2023class}) designed for convolutional networks, as we use transformer-based foundation models; and methods already represented by included families (MLKD \citep{yang2023multi}, CTKD \citep{li2023curriculum}).
\paragraph{Unlabeled data for knowledge distillation.}
Distillation can exploit unlabeled data by weighting samples by the likelihood of an incorrect teacher pseudo-label \citep{iliopoulos2022weighted}, mixing the student’s prediction into the target \citep{kontonis2023slam}, or using a bounded loss instead of filtering \citep{feng2021can}.
%
%
Hard pseudo-labels can be used with a confidence gate \citep{lee2013pseudo}, refined for long tails by class-wise thresholds \citep{zhang2021flexmatch}, distribution alignment \citep{kim2020distribution} or class-rebalanced selection \citep{wei2021crest} (App.~\ref{app:pseudo_gate}).
We exclude long-tailed semi-supervised methods based on a student feedback loop (DASO \citep{oh2022daso}, ACR \citep{wei2023acr}, SimPro \citep{du2024simpro}, CPE \citep{ma2024three} and CPG \citep{hou2026keep}), consistency regularization \citep{sohn2020fixmatch}, which relies on strong single-view augmentation, and self-supervised pretraining on unlabeled data \citep{caron2020unsupervised, yang2020rethinking}, redundant with our self-supervised backbone \citep{simeoni2025dinov3} given the small unlabeled set.

\section{The \tropix Benchmark}
\label{sec:task_benchmark}

\subsection{Two Tropical Datasets}
\label{sec:dataset}

Our first dataset comes from Barro Colorado Island (BCI), Panama, the most studied tropical ecological site in the world \citep{Wirth2003}, covering the $50$-ha forest dynamics plot \citep{Vasquez2023} and additional raw data from outside it~\citep{raw_data}.
It comprises $2{,}945$ labeled crowns across $65$ species and $2{,}516$ unlabeled close-ups.
The second dataset, from Tiputini Biodiversity Station (TBS), Ecuador, one of the most biodiverse areas in the world ~\citep{valencia2004tree}, contains $3{,}974$ labeled crowns across $157$ species and $4{,}036$ unlabeled close-ups~\citep{raw_data}.

\paragraph{Imagery and annotation (both sites).}
Data acquisition follows the two-stage HARPIA workflow~\citep{laliberte2026harpia}.  
Wide-angle mapping flights first produce a $2$-cm ground sample distance (GSD) RGB orthomosaic and a digital surface model (DSM), from which individual crowns are segmented with CanopyRS~\citep{baudchon2026selvabox}.
Using each crown’s center and DSM height, the drone then hovers ${\sim}6\,\text{m}$ above the canopy to capture telephoto close-ups ($0.4\,\text{mm}$ GSD).
Each tree thus has two paired views: a \textbf{crown-view image}, the orthomosaic cropped to the crown’s bounding box with a $32\,\text{px}$ buffer, and a \textbf{close-up image}, the raw nadir telephoto frame of a local foliage patch.
For the labeled set, randomly selected crowns were annotated at the species level by an expert botanist and reviewed by two independent experts, retaining only consensus identifications.

\paragraph{Species masks in close-ups.}
For each labeled close-up, an expert-drawn mask delineates the target species from surrounding vegetation (Fig.~\ref{fig:split_chips}). We use these masks to ensure the model focuses on the target, discarding samples with $<30\%$ overlap across views (Tab.~\ref{tab:recipe_ablations}, App.~\ref{sec:bench_mask_filtering}).

\paragraph{Unlabeled cross-scale pairs.}
Unlabeled close-ups are paired with corresponding crown-view images to form the unlabeled set $\mathcal{D}_U$ (Sec.~\ref{sec:task_definition}). As they lack crown masks, the teacher’s logits are mean-pooled over all close-up tiles. To prevent leakage into evaluation, unlabeled crowns are kept more than $1\,\text{m}$ from validation and test regions (Sec.~\ref{sec:split}).


\subsection{Geospatial Split}
\label{sec:split}
Random splits induce spatial autocorrelation between partitions~\citep{ploton2020spatial}: neighbouring crowns share context pixels, letting models rely on background rather than species cues. 
Conversely, splitting by large blocks or sites would exclude most rare species from evaluation, given sparse annotations and long-tailed species distributions (Fig.~\ref{fig:teaser}).
We therefore optimize the partition to retain as many species as possible while preventing  pixel leakage (see Fig.~\ref{fig:dataset_overview}, App.~\ref{app:datasets}, with per-species counts provided in App.~\ref{app:species}).

\paragraph{Spatial clusters.}
Each crown polygon is expanded by a $1\,\text{m}$ buffer, and crowns with overlapping bounding boxes are merged into clusters via union-find. Assigning each cluster to a single partition ensures crowns from different splits lie at least $2\,\text{m}$ apart and do not share context pixels.

\paragraph{Allocation.}
A Mixed-Integer Linear Program assigns clusters to train, validation and test, targeting 60/15/25\% proportions.
This guarantees each evaluated species at least one training and three test crowns, and minimizes the deviation of each species’ share from its target. Species that cannot meet these floors are dropped, rarest first (App.~\ref{app:split}). 
Validation has no floor, so $14$ of $65$ BCI species and $88$ of $157$ TBS species lack validation crowns (App.~\ref{app:species}); 
whereas test data covers all species.


\subsection{Task Definition}
\label{sec:task_definition}

Each tree crown $i$ has a crown-view image $x_i^{\text{low}}\in\mathcal{X}^{\text{low}}$ and a paired close-up image $x_i^{\text{high}}\in\mathcal{X}^{\text{high}}$. 
A subset is labeled at the species level $y_i\in\mathcal{Y}=\{1,\dots,K\}$ whose distribution is long-tailed. 
At training time we observe two disjoint sets: 
a \emph{labeled set} $\mathcal{D}_L=\{(x_i^{\text{low}},x_i^{\text{high}},y_i)\}_{i=1}^{N_L}$, and an \emph{unlabeled set} $\mathcal{D}_U=\{(x_j^{\text{low}},x_j^{\text{high}})\}_{j=1}^{N_U}$. 
Only the crown-view image is available at deployment. We train a classifier $f(\cdot\,;\theta):\mathcal{X}^{\text{low}}\to\mathbb{R}^K$, relying only on crown-views, as
\begin{equation}
  \min_{\theta}\;\mathbb{E}_{(x^{\text{low}},y)\sim P_{\text{train}}}\big[\mathcal{L}\big(f(x^{\text{low}};\theta),\,y\big)\big],
  \label{eq:task}
\end{equation}
where $\mathcal{L}$ is a given loss function.
To reach the best classifier, we explore teacher-student approaches exploiting the relationship between close-up and crown-view modalities.
The teacher $f_T:\mathcal{X}^{\text{high}}\to\mathbb{R}^K$ is a pretrained backbone (Tab.~\ref{tab:loss_grid}), fine-tuned once on the labeled close-ups $\{(x_i^{\text{high}},y_i)\}_{i=1}^{N_L}$, and never updated.
Its logits $t=f_T(x^{\text{high}})$ are available for $\mathcal{D}_L\cup\mathcal{D}_U$ in training, but cannot be used in inference, since no close-up data is available.
The student $f_S:\mathcal{X}^{\text{low}}\to\mathbb{R}^K$ is also a pretrained backbone which will learn useful features from the teacher while seeing only the crown-views.
We propose setups based on losses optimized with $\mathcal{D}_L$, $\mathcal{D}_U$, or $\mathcal{D}_L\cup\mathcal{D}_U$ (Sec.~\ref{sec:objectives}).




\subsection{Evaluation Metrics}
\label{sec:metrics}

We report global and per-group metrics on the test split of each site, separately for crown-view and close-up images.
Each image is evaluated with a sliding window ($336\,\text{px}$, $0.50$ overlap; App.~\ref{sec:bench_tilescale},~\ref{sec:bench_aggregation}), and predictions average tile softmax outputs: $\bar{p}_i = \frac{1}{T_i}\sum_{t=1}^{T_i} \mathrm{softmax}\big(f(x_{i,t})\big), \hat{y}_i = \arg\max_{c}\, \bar{p}_{i,c}$, where $T_i$ is the number of tiles in image $i$.

\paragraph{Global metrics.}
\emph{Top-1} is the fraction of test samples whose highest-scoring predicted species is the correct one. 
We report \emph{Top-1} accuracy and \emph{Macro-F1}, which weights every species equally:
$\mathrm{F1}_{\text{macro}}=\frac{1}{K}\sum_{c=1}^{K}\mathrm{F1}_c$,
where $\mathrm{F1}_c$ is the harmonic mean of the precision and recall for species $c$.
As every species has at least three test crowns (Sec.~\ref{sec:split}), test macro-F1 covers all $K$ species.
Checkpoints are selected on validation macro-F1, computed over species with a validation crown or a validation prediction; a species predicted without validation support scores $\mathrm{F1}_c{=}0$, penalizing tail predictions without affecting rare-species recall. Species with validation crowns ($51$ at BCI, $69$ at TBS) span all three groups: Head, Medium and Tail (App.~\ref{app:species}).

\paragraph{Head--Medium--Tail metrics.}
\label{sec:htm}
Species are ranked by training frequency and split into three groups of equal training mass (Fig.~\ref{fig:teaser}, Fig.~\ref{fig:dataset_overview}), assigning tied species to the lower group. Per-group macro-F1,
 $\mathrm{F1}_{G}=\frac{1}{|G|}\sum_{c\in G}\mathrm{F1}_c$,
attributes gains or losses to specific parts of the distribution.

\section{Experimental Setup and Frameworks}
\label{sec:setup}

\subsection{Fixed Training and Evaluation Recipe}
\label{sec:methods_protocol}

All experiments share one locked recipe (Tab.~\ref{tab:shared_recipe}), set by controlled sweeps, with close-up hyperparameters from a Bayesian search \citep{turner2021bayesian} (App.~\ref{supp:hparams}). Where a choice departs from its sweep’s best, we favor compute, deployability and a canonical recipe, with trade-offs stated in the appendix. Models are fine-tuned with AdamW and a cosine schedule for $100$ epochs (App.~\ref{app:recipe_details}, ~\ref{app:recipe_ablations}).

\begin{table}[t!]
\centering\footnotesize
\begin{tabular}{@{}ll@{}}
\toprule
Choice & Setting \\
\midrule
Tile placement & Tile first, then augment [App.~\ref{sec:bench_augmentation}] \\
Tile resolution & Sliding window, $336\,\text{px}$ [App.~\ref{sec:bench_tilescale}] \\
Augmentation & D4 ($90^\circ$ rotations and flips) [App.~\ref{sec:bench_aug_strength}] \\
Sampling density & 8 tiles/crown/epoch [App.~\ref{sec:bench_tile_sampling}] \\
Coverage filter & $\ge 30\%$ inside crown mask [App.~\ref{sec:bench_mask_filtering}] \\
Stride overlap & $0.50$ [App.~\ref{sec:bench_mask_filtering}] \\
Context & Retained (no masking) [App.~\ref{sec:bench_mask_filtering}] \\
Test tiling & Exhaustive tiles, no pixel mask [App.~\ref{app:recipe_details}] \\
Test aggregation & Mean of per-tile softmax [App.~\ref{sec:bench_aggregation}] \\
\bottomrule
\end{tabular}
\caption{\textbf{Fixed experimental recipe.} 
Settings shared by all experiments, each justified by a controlled ablation in App.~\ref{app:recipe_ablations}.
}
\label{tab:shared_recipe}
\end{table}

\paragraph{Model input.}\label{sec:model_input} 
The student processes $336\times336$ px tiles of the crown-view image, keeping the surrounding canopy as context, extracted with a $0.50$-overlap sliding window (on average $27$ tiles per crown at BCI and $22$ at TBS; Tab.~\ref{tab:tile_counts}).
Each training epoch samples $8$ tiles per crown among those with at least $30\%$ of their area inside the crown mask, and each batch of $64$ tiles holds $8$ tiles from $8$ crowns. 
At test time, all tiles of the bounding box are evaluated without masking and their softmax outputs averaged (Sec.~\ref{sec:metrics}).
Each tile inherits its crown's label and, for distillation, its crown's teacher logits, 
mean-pooled over the close-up tiles, so the losses of Eq.~\eqref{eq:objective} are averaged over tiles. Tile size and sampling are set by ablations (App.~\ref{sec:bench_tilescale},~\ref{sec:bench_tile_sampling}).

\paragraph{Backbone.}
Student and teacher both use DINOv3 ViT-B/16, selected from a screen of $15$ backbones under linear probing and fine-tuning on BCI (App.~\ref{sec:backbone_eval}).


\subsection{A Shared Training Objective}
\label{sec:objectives}

\paragraph{Notation.} Let $z_i=f_S(x_i^{\text{low}};\theta)\in\mathbb{R}^K$ be the student's logits for the crown-view $i$,
and $t_i=f_T(x_i^{\text{high}})\in\mathbb{R}^K$ the teacher's logits with respect to the aligned close-up, precomputed once per crown. We use $\sigma(\cdot)$ to denote the softmax function, and $\pi_c=N_c/N_L$ the class frequency in $\mathcal{D}_L$.
\paragraph{Two base losses.} 
Since the data is long-tailed, we use a variation of the cross-entropy loss designed for long-tailed data, the balanced-softmax cross-entropy (BSM) \citep{ren2020balanced}.
%
We also use the unsupervised temperature-scaled KD loss for teacher-student alignment 
at the logit level \citep{hinton2015distilling},
\begin{equation}
  \mathcal{L}_{\text{KD}}(z,t)=T^2\,\mathrm{KL}\big(\sigma(t/T)\,\Vert\,\sigma(z/T)\big),
\label{eq:loss_kd}
\end{equation}
where $\mathrm{KL}$ is the KL-divergence and $T$ is the temperature.

\paragraph{Batches.} 
Let $\mathcal{D}{=}\mathcal{D}_L\cup\mathcal{D}_U$ be the training set, with $\mathcal{D}_L\cap\mathcal{D}_U{=}\emptyset$, and $B\subset\mathcal{D}$ a mini-batch drawn uniformly at random. let $B_L{=}B\cap\mathcal{D}_L$ and $B_U{=}B\cap\mathcal{D}_U$ be the labeled and unlabeled mini-batches respectively.
When $\mathcal{D}_U$ is not used, $\mathcal{D}{=}\mathcal{D}_L$ and $B_U{=}\emptyset$. For a given $B$, the student minimizes

\vspace{-13pt}
\begin{equation}
  \mathcal{L}_B =
  \qquad \underbrace{\mathcal{L}^{L}_{\text{BSM}}}_{\mathclap{\text{\scriptsize (i) supervised}}}
  \qquad + \lambda_L\,
  \underbrace{\mathcal{L}^{L}_{\text{KD}}}_{\mathclap{\text{\scriptsize (ii) teacher on labeled}}}
  \qquad \,\,\,+ \lambda_U\,
  \underbrace{\mathcal{L}^{U}_{}}_{\mathclap{\text{\scriptsize (iii) teacher on unlabeled}}},
  \label{eq:objective}
\end{equation}
where the superscript denotes the crowns a term is averaged over ($L$: labeled, $U$: unlabeled). The loss terms above are:
\begin{eqnarray}
  \mathcal{L}^{L}_{\text{BSM}} &=& \tfrac{1}{|B_L|}\textstyle\sum_{i\in B_L}\mathcal{L}_{\text{BSM}}(z_i,y_i),
\label{eq:loss_batch_bsm_labeled}\\
  \mathcal{L}^{L}_{\text{KD}}  &=& \tfrac{1}{|B_L|}\textstyle\sum_{i\in B_L}\mathcal{L}_{\text{KD}}(z_i,t_i),
\label{eq:loss_batch_kd_labeled}\\
  \mathcal{L}^{U}  &=& \tfrac{1}{|B_U|}\textstyle\sum_{j\in B_U}w_j\,\mathcal{L}_{\text{unl}}(z_j,t_j),
\label{eq:loss_batch_unlabeled}
\end{eqnarray}
where $w_j\ge 0$ is a per-crown weight ($w_j{=}1$ for Vanilla KD; weighted methods normalize it to mean one over $\mathcal{D}_U$). The teacher acts on an unlabeled crown in one of two ways. \emph{Soft}: $\mathcal{L}_{\text{unl}}{=}\mathcal{L}_{\text{KD}}(z_j,t_j)$, matching its whole distribution. \emph{Hard}: $\mathcal{L}_{\text{unl}}{=}\mathcal{L}_{\text{BSM}}(z_j,\hat y_j)$, with $\hat y_j{=}\arg\max_c t_{j,c}$, taking its top class as a label; for the hard loss, $B_U$ (in the sum and in $|B_U|$) contains only the crowns the method kept.

\subsection{Learning Frameworks}
\label{sec:fw_labeled}

\tropix compares five learning frameworks (Tab.~\ref{tab:regimes}), each defined by a $(\lambda_L,\lambda_U)$ setting of Eq.~\eqref{eq:objective}, with a soft or hard unlabeled term (iii). 
Methods are presented in Section~\ref{sec:related} and listed by family in Table~\ref{tab:directions} (App.~\ref{app:related}).

\begin{table}[t!]
\centering\footnotesize
\setlength{\tabcolsep}{3pt}
\ShrinkToFit{%
\begin{tabular}{@{}lcccc@{}}
\toprule
 & \multicolumn{2}{c}{Labeled $\mathcal{D}_L$} & \multicolumn{2}{c}{Unlabeled $\mathcal{D}_U$} \\
\cmidrule(lr){2-3}\cmidrule(lr){4-5}
Framework & (i) supervised & (ii) $\lambda_L$ & (iii) $\lambda_U$ & (iii) loss \\
\midrule
Reference                 & \yes & \no & \no & --   \\
Labeled                   & \yes & \yes & \no & --   \\
Unlabeled                 & \yes & \no & \yes & soft \\
Labeled + unlabeled, soft & \yes & \yes & \yes & soft \\
Labeled + unlabeled, hard & \yes & \yes & \yes & hard \\
\bottomrule
\end{tabular}%
}
\caption{\textbf{Learning frameworks: which loss for which set.} Each row sets the weights of Eq.~\eqref{eq:objective}: \yes{} marks a term that is on and \no{} one that is off. The supervised term (i) is on in every row; when on, $\lambda_L$ is tuned and $\lambda_U$ is fixed to one, so that the unlabeled loss is measured untuned (App.~\ref{supp:bench_hparams}). \emph{Soft}: distillation on the teacher's distribution. \emph{Hard}: the teacher's top class used as a label.}
\label{tab:regimes}
\end{table}

\paragraph{Reference} (Eq. \ref{eq:loss_batch_bsm_labeled}) ($\lambda_L{=}\lambda_U{=}0$).
We train all thirteen long-tailed methods with term (i) only, on crown-view and close-up images. 
BSM (Eq.~\ref{eq:loss_batch_bsm_labeled}) performs best on both views: the close-up BSM model (one seed, chosen on validation) serves as teacher for all KD frameworks, and the crown-view BSM model sets the bar for every teacher (Tab.~\ref{tab:lt_baselines_full}, Sec.~\ref{sec:res_noteacher}).

\paragraph{Labeled KD} (Eq. \ref{eq:loss_batch_bsm_labeled}, \ref{eq:loss_batch_kd_labeled}) ($\lambda_L{>}0$, $\lambda_U{=}0$). Output-level methods compare logits $(z,t)$ via term (ii), while feature-level methods compare intermediate features, replacing term (ii) with their own loss alongside $\mathcal{L}^{L}_{\text{BSM}}$ (App.~\ref{supp:bench_hparams}).

\paragraph{Unlabeled} (Eq. \ref{eq:loss_batch_bsm_labeled}, \ref{eq:loss_batch_unlabeled}) ($\lambda_L{=}0$, $\lambda_U{>}0$). 
The teacher softly supervises unlabeled crowns via term (iii) alongside (i).
\paragraph{Labeled + unlabeled, soft} (Eq. \ref{eq:loss_batch_bsm_labeled}, \ref{eq:loss_batch_kd_labeled}, \ref{eq:loss_batch_unlabeled}) ($\lambda_L,\lambda_U{>}0$). 
Terms (ii) and soft (iii) are both active; methods differ in how term (iii) is weighted or shaped (Tab.~\ref{tab:directions}, App.~\ref{app:related}).

\paragraph{Labeled + unlabeled, hard} (Eq. \ref{eq:loss_batch_bsm_labeled}, \ref{eq:loss_batch_kd_labeled}, \ref{eq:loss_batch_unlabeled}) ($\lambda_L,\lambda_U{>}0$)
Term (iii) uses the teacher’s top class $\hat y_j$ as label (hard), with prior $\pi$ from labeled counts, keeping only crowns passing the method’s confidence gate (App.~\ref{app:pseudo_gate}).

\subsection{Reliability-Weighted Knowledge Distillation}
\label{sec:suggested_baseline}

Unlabeled crowns are not equally informative: distillation adds little where the student already knows the species, and noise where the teacher is unsure. We therefore weight each unlabeled crown’s distillation term by
\begin{equation}
  w_i \;\propto\; \max\!\big(\big(1-c_S(i)\big)\,c_T(i),\;\phi\big),
\end{equation}
where $c_T(i)$ is the teacher's top-class confidence on the close-up, $c_S(i)$ that of a fixed reference crown-view student, and $\phi$ a floor parameter. 
Both are needed since, across scales, the student cannot assess from its own input whether the teacher is right. \textit{Weighted}~\citep{iliopoulos2022weighted} also uses both, but only to down-weight likely wrong targets via a $k$-NN fitted on validation crowns, otherwise weighting crowns roughly equally. Our weight additionally targets crowns where the student needs the teacher, without requiring validation data.

Both confidences come from BSM models, as cross-entropy models are overconfident on common species, and $c_S$ is computed once before training so the student cannot suppress its own distillation. Since teacher confidence varies across sites, $c_T$ is divided by its unlabeled-set mean and weights are normalized to mean one, preserving the average strength $\lambda_U$. No floor is applied by default ($\phi$ is ablated). The setup follows Tab.~\ref{tab:benchmark}, with details in App.~\ref{sec:method}.


\subsection{Evaluation Protocol}
\label{sec:exp_benchmark}

All frameworks share one protocol in Table~\ref{tab:benchmark}: the BSM student of Eq.~\eqref{eq:objective} with prior from the labeled training counts, 
the same unlabeled set, and one fixed close-up teacher per dataset, isolating what the student can extract from it (the close-up BSM seed with the best validation macro-F1 among five).
Models are evaluated at the best validation macro-F1 checkpoint, without post-hoc adjustment.

\paragraph{Tuning budget.} 
Vanilla KD, which provides $\lambda_L$ and $T$ to other methods, receives an extensive search over ten cross-entropy shares. 
The unlabeled weight is fixed to $\lambda_U{=}1$ for all unlabeled-set methods, measuring their contribution without tuning. 
Other methods are tuned over six configurations around their published values, except DIST, ZScoreKD, LDRLD and SKD, which have no hyperparameters (App.~\ref{supp:bench_hparams}).
Each configuration is run once in the labeled-only setting and ranked by validation macro-F1, the best is run over five seeds.
We report means and standard deviations, reflecting training randomness only. For the signal analysis (Sec.~\ref{sec:signal_existence}), the \emph{gap recovered} is the gain of a partial close-up budget over crown-only prediction, relative to the gain of the full close-up oracle; it can exceed one.


\section{Results}
\label{sec:results}

\begin{table}[t!]
\centering\footnotesize
\setlength{\tabcolsep}{3pt}
\resizebox{0.8\linewidth}{!}{%
\begin{tabular}{@{}lrrrr@{}}
\toprule
Model & Macro-F1 & Head & Medium & Tail \\
\midrule
Crown-view \lpsym   & 45.39\std{0.78} & 84.59\std{1.42} & 75.68\std{0.52} & 36.38\std{0.95} \\
Close-up \lpsym     & \textbf{70.10}\std{1.30} & 92.68\std{0.51} & 88.93\std{0.37} & \textbf{64.64}\std{1.65} \\
\rowcolor{gray!25}\quad \emph{Gap}      & $+$24.71 & $+$8.09 & $+$13.25 & $+$28.26 \\
Both views \lpsym   & 64.47\std{3.23} & \textbf{93.77}\std{1.79} & \textbf{89.03}\std{0.59} & 57.36\std{4.07} \\
\midrule
Crown-view \ftsym   & 60.17\std{1.60} & 91.57\std{0.87} & 84.46\std{1.56} & 52.94\std{2.04} \\
Close-up \ftsym)    & \textbf{74.27}\std{1.17} & 94.73\std{0.42} & 91.11\std{0.51} & \textbf{69.36}\std{1.47} \\
\rowcolor{gray!25}\quad \emph{Gap}      & $+$14.10 & $+$3.16 & $+$6.65 & $+$16.42 \\
Both views \ftsym  & 71.75\std{3.77} & \textbf{95.08}\std{1.59} & \textbf{91.52}\std{1.49} & 66.04\std{4.44} \\
\bottomrule
\end{tabular}
}
\caption{\textbf{Modality performance gap on BCI test set.} 
\lpsym:~linear probing, \ftsym:~full fine-tuning. \emph{Gap} is close-up minus crown-view; \emph{Both views} concatenates the crown-view and close-up embeddings into a single head. \textbf{Bold} denotes best among the three models.}
\label{tab:signal_gap}
\end{table}

\subsection{What signal exists across scales}
\label{sec:signal_existence}

\paragraph{Close-ups carry signal the crown-views lack.} 
The close-up model outperforms the crown-view model by $24.7$ macro-F1 with linear probes and $14.1$ after fine-tuning (Tab.~\ref{tab:signal_gap}).
The gap grows for rare species ($+8.1$, $+13.3$ and $+28.3$ on Head, Medium and Tail with probes; $+3.2$ on Head against $+16.4$ on Tail after fine-tuning), as common species have enough examples to learn their canopy appearance, while rare ones may only be distinguished by mm-scale details (leaves, bark, flowers).
Fine-tuning benefits the crown-view model most ($+14.8$ against $+4.2$), as pretrained features already suit leaf- and bark-scale texture but not centimeter-scale canopy crops. 
Combining both views ($71.8$) does not outperform the close-up alone ($74.3$, within one standard deviation): once leaves, bark and flowers are visible, crown pixels add little. 
We therefore treat the close-up model as an upper bound for the crown-view student.

\begin{figure}[t]
\centering
\includegraphics[width=0.82\linewidth]{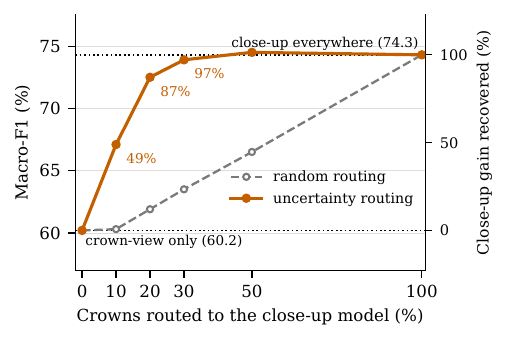}
\caption{\textbf{Routing close-ups to the most uncertain crowns.} 
Crown-view student macro-F1 when its most uncertain crowns are classified by the close-up model, against routing the same number of random crowns (BCI test; cross-entropy fine-tuning).
Right axis: share of the full close-up gain recovered (0\%: crown-view only; 100\%: close-up everywhere). Details in Tab.~\ref{tab:ask_curve}, App.~\ref{app:signal}.}
\label{fig:routing}
\end{figure}

\paragraph{Where the close-up is needed.} 
Routing the $20\%$ of crowns with the lowest student confidence to the close-up model recovers $87\%$ of the full gain ($97\%$ at $30\%$), against $12\%$ for random crowns (Fig.~\ref{fig:routing}; App.~\ref{app:signal}).
Student uncertainty thus identifies where crown pixels are insufficient without labels, suggesting that focused distillation should outperform uniform distillation (Sec.~\ref{sec:res_baseline}).
Moreover, labels are definitely a bottleneck for crown-view: its macro-F1 rises from $46.6$ with a quarter of the labeled crowns to $64.9$ with all, mostly on the Tail (Fig.~\ref{fig:data_curve}; App.~\ref{app:signal}). A teacher could supply information for the missing rare-species examples on unlabeled crowns (Sec.~\ref{sec:res_unlabeled}).

\paragraph{Why we transfer through labels.} 
The two views differ in scale and extent, and their features barely align: between independently fine-tuned encoders, same-depth linear CKA stays below $0.16$ up to block $10$, reaches $0.73$ only at the last block (see Tab.~\ref{tab:cka_bsm} and App.~\ref{app:signal}). A ridge regressor predicts close-up embeddings from crown-view ones with $R^2{=}0.61$, but only $0.41$ on Tail species (Tab.~\ref{tab:predictability}), where close-ups help most. 
Lacking pixel correspondence and shared features, the views share only the label space, so \tropix asks how much a teacher can transfer through its outputs.

\subsection{Long-tail baselines}
\label{sec:res_noteacher}

\paragraph{Long-tail adjustment is a necessary first step, not a solution.} 
Balanced softmax (BSM) performs best on crown-view images, with $64.9{\pm}1.0$ macro-F1, $4.7$ points above cross-entropy (Tab.~\ref{tab:lt_baselines_full}). Adding the log class prior to the logits prevents the classifier from focusing on common species without reweighting individual crowns, which also benefits the Head ($91.6{\to}93.4$) since fewer rare crowns are misassigned to common species. The remaining errors are those the crown pixels cannot resolve without enough data. BSM also leads on close-ups ($77.3$ vs. $74.3$), and a long-tail teacher provides better targets (Tab.~\ref{tab:loss_grid}), so we distill from the close-up BSM seed with the best validation macro-F1.
\paragraph{Reweighting fails with few rare crowns, especially on weak features.} 
Resampling, CB-loss, Focal and LDAM all fall below cross-entropy, by $3.5$ points on average: with a handful of crowns per rare species, reweighting mostly leads the backbone to memorize them, and CB-loss, the most aggressive, is also the least stable across seeds (${\pm}8.6$). 
BCL comes close to BSM ($63.8{\pm}2.8$) without outperforming it despite its additional contrastive term on top of BSM. These methods cost fewer points on close-ups, and cRT, which retrains only the classifier on balanced data, helps the close-up model ($+1.1$) but hurts the crown-view one ($-2.1$): rebalancing the classifier only pays off when the features already separate the species.

\begin{table}[t!]
\centering\footnotesize
\setlength{\tabcolsep}{4pt}
\resizebox{0.8\linewidth}{!}{%
\begin{tabular}{@{}lrrrr@{}}
\toprule
Predicted from the other view & All & Head & Medium & Tail \\
\midrule
Close-up from crown-view ($R^2$) & 0.61 & 0.74 & 0.63 & 0.41 \\
Crown-view from close-up ($R^2$) & 0.58 & 0.67 & 0.57 & 0.41 \\
\bottomrule
\end{tabular}
}
\caption{\textbf{Cross-view embedding prediction with ridge regression} (fine-tuned embeddings, BCI test; $R^2$ per species group). Each view is only partly predictable from the other, dropping to $0.41$ on Tail species in both directions.}
\label{tab:predictability}
\end{table}

\begin{figure}[t!]
  \centering
  \includegraphics[width=0.8\linewidth]{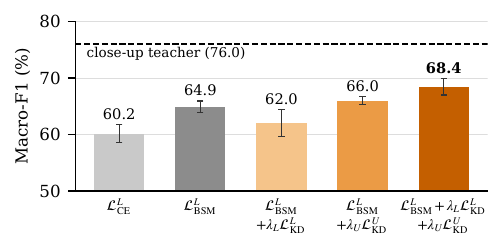}
  \caption{\textbf{Contribution of each supervision source} (BCI crown-view macro-F1, mean$\pm$std over seeds). The x-axis lists the loss terms of Eq.~\eqref{eq:objective}; the three KD bars share the Vanilla KD loss and BSM close-up teacher, differing only in distillation data (Tab.~\ref{tab:benchmark}). Dashed line: close-up teacher upper bound ($76.0$).}
  \label{fig:ladder_bars}
\end{figure}

\begin{table*}[t]
\centering
\scriptsize
\setlength{\tabcolsep}{2.5pt}
\resizebox{0.95\textwidth}{!}{%
\begin{tabular}{@{}llcccccc|cccccc|c@{}}
\toprule
 & & \multicolumn{6}{c|}{\textbf{Crown-view}} & \multicolumn{6}{c|}{\textbf{Close-up}} & \\
\cmidrule(lr){3-8}\cmidrule(lr){9-14}
Paradigm & Method & Top-1 & mF1 & \cellcolor{gray!15}$\Delta$ & Head & Med. & Tail & Top-1 & mF1 & \cellcolor{gray!15}$\Delta$ & Head & Med. & Tail & Avg. rank \\
\midrule
Standard ERM & Standard CE & 82.2\std{0.8} & 60.2\std{1.6} & \cellcolor{gray!15}-- & 91.6\std{0.9} & 84.5\std{1.6} & 52.9\std{2.0} & \underline{89.3\std{0.4}} & 74.3\std{1.2} & \cellcolor{gray!15}-- & 94.7\std{0.4} & 91.1\std{0.5} & 69.4\std{1.5} & 4.5 \\
\cmidrule(lr){1-15}
\multirow{2}{*}{Resampling} & CB-Sampler~\citep{kang2020decoupling} & 79.9\std{0.4} & 55.9\std{1.0} & \cellcolor{gray!15}$-$4.2 & 89.0\std{1.3} & 81.5\std{0.9} & 48.3\std{1.4} & 87.7\std{0.3} & 71.9\std{1.5} & \cellcolor{gray!15}$-$2.4 & 93.4\std{0.2} & 89.3\std{0.9} & 66.8\std{2.0} & 12.0 \\
 & Sqrt-Sampler~\citep{kang2020decoupling} & 80.8\std{1.7} & 57.3\std{1.9} & \cellcolor{gray!15}$-$2.9 & 90.5\std{1.4} & 83.2\std{2.1} & 49.6\std{2.1} & 88.4\std{0.3} & 73.5\std{0.7} & \cellcolor{gray!15}$-$0.8 & 94.1\std{0.6} & 90.6\std{0.8} & 68.5\std{0.9} & 9.2 \\
\cmidrule(lr){1-15}
\multirow{3}{*}{\shortstack[l]{Cost-Sensitive\\Reweighting}} & Inverse-Freq (W-CE) & 81.2\std{1.2} & 58.0\std{1.5} & \cellcolor{gray!15}$-$2.1 & 91.1\std{1.1} & 84.0\std{2.0} & 50.3\std{1.7} & 89.0\std{0.4} & 74.3\std{0.8} & \cellcolor{gray!15}0.0 & 94.5\std{0.8} & 90.8\std{0.9} & 69.5\std{0.9} & 6.2 \\
 & CB-Loss~\citep{cui2019class} & 76.8\std{7.1} & 54.0\std{8.6} & \cellcolor{gray!15}$-$6.2 & 88.5\std{4.3} & 77.5\std{10.0} & 46.7\std{8.6} & 88.7\std{0.4} & 73.5\std{1.3} & \cellcolor{gray!15}$-$0.8 & 94.4\std{0.6} & 90.4\std{0.5} & 68.5\std{1.7} & 10.8 \\
 & Focal Loss~\citep{lin2017focal} & 81.3\std{0.8} & 58.8\std{1.5} & \cellcolor{gray!15}$-$1.4 & 90.6\std{0.8} & 83.4\std{1.3} & 51.4\std{1.8} & 88.5\std{0.5} & 72.5\std{1.3} & \cellcolor{gray!15}$-$1.8 & 94.6\std{0.5} & 90.8\std{1.1} & 67.2\std{1.4} & 7.3 \\
\cmidrule(lr){1-15}
\multirow{2}{*}{\shortstack[l]{Margin-Based\\Bounds}} & LDAM~\citep{cao2019learning} & 80.6\std{1.2} & 56.9\std{2.3} & \cellcolor{gray!15}$-$3.3 & 90.9\std{0.8} & 81.4\std{1.6} & 49.4\std{2.7} & 88.7\std{0.5} & 72.4\std{1.2} & \cellcolor{gray!15}$-$1.9 & 95.2\std{0.7} & 92.0\std{0.7} & 66.7\std{1.5} & 8.3 \\
 & LDAM-DRW~\citep{cao2019learning} & 80.3\std{1.1} & 56.1\std{2.2} & \cellcolor{gray!15}$-$4.1 & 90.9\std{0.8} & 81.0\std{1.6} & 48.5\std{2.6} & 88.8\std{0.5} & 72.5\std{1.2} & \cellcolor{gray!15}$-$1.8 & 95.1\std{0.6} & 91.9\std{0.8} & 66.9\std{1.5} & 8.4 \\
\cmidrule(lr){1-15}
\multirow{3}{*}{\shortstack[l]{Logit-Level\\Adjustments}} & $\tau$-Normalization~\citep{kang2020decoupling} & 81.2\std{0.6} & 61.9\std{1.4} & \cellcolor{gray!15}+1.7 & 92.2\std{1.0} & 84.6\std{1.4} & 55.0\std{1.7} & 88.3\std{0.7} & 74.8\std{1.1} & \cellcolor{gray!15}+0.5 & 94.5\std{0.6} & 90.5\std{0.5} & 70.2\std{1.4} & 5.2 \\
 & Weight Balancing (WB)~\citep{alshammari2022long} & 81.7\std{1.1} & 59.1\std{1.6} & \cellcolor{gray!15}$-$1.1 & 91.8\std{0.5} & 84.7\std{1.3} & 51.5\std{1.9} & 88.7\std{0.7} & 74.2\std{1.9} & \cellcolor{gray!15}$-$0.1 & 94.2\std{0.5} & 90.3\std{0.6} & 69.5\std{2.3} & 6.2 \\
 & Balanced Softmax (BSM)~\citep{ren2020balanced} & \textbf{83.7\std{0.6}} & \textbf{64.9\std{1.0}} & \cellcolor{gray!15}\textbf{+4.7} & \underline{93.4\std{1.0}} & \textbf{86.1\std{1.5}} & \textbf{58.5\std{1.1}} & \textbf{89.8\std{0.4}} & \textbf{77.3\std{1.1}} & \cellcolor{gray!15}\textbf{+3.0} & \underline{95.4\std{0.3}} & \textbf{92.4\std{0.8}} & \textbf{72.9\std{1.2}} & \textbf{1.2} \\
\cmidrule(lr){1-15}
\multirow{2}{*}{\shortstack[l]{Decoupled \&\\Contrastive}} & Decoupled (cRT)~\citep{kang2020decoupling} & 78.2\std{10.5} & 58.0\std{9.4} & \cellcolor{gray!15}$-$2.1 & 89.2\std{9.0} & 80.7\std{8.5} & 51.1\std{9.7} & 88.1\std{0.6} & \underline{75.4\std{1.4}} & \cellcolor{gray!15}\underline{+1.1} & 94.2\std{0.6} & 90.6\std{0.6} & \underline{70.9\std{1.7}} & 8.3 \\
 & Contrastive (BCL)~\citep{zhu2022balanced} & \underline{82.8\std{1.2}} & \underline{63.8\std{2.8}} & \cellcolor{gray!15}\underline{+3.6} & \textbf{93.8\std{0.9}} & \underline{85.9\std{1.6}} & \underline{57.1\std{3.3}} & 88.2\std{0.9} & 74.3\std{2.3} & \cellcolor{gray!15}0.0 & \textbf{95.6\std{0.4}} & \underline{92.2\std{1.1}} & 69.1\std{2.8} & \underline{3.4} \\
\bottomrule
\end{tabular}%
}
\caption{\textbf{Single-scale long-tailed baselines} on BCI test crowns ($N=756$, 65 species), trained on crown-view images (left) and on close-ups (right), recipe as in Table~\ref{tab:shared_recipe}. Test top-1, macro-F1 and Head/Medium/Tail F1 (\%) at the best validation macro-F1 checkpoint, mean\std{\text{std}} over five seeds. $\Delta$ (grey column): macro-F1 minus Standard CE of the same view; the best $\Delta$ per view in blue. Bold: best, underline: second best in each column. Avg. rank: mean rank over all metrics (lower is better; App.~\ref{supp:bench_hparams}).}
\label{tab:lt_baselines_full}
\end{table*}

\begin{table*}[t]
\centering\footnotesize
\setlength{\tabcolsep}{2.5pt}
\resizebox{0.82\textwidth}{!}{%
\begin{tabular}{@{}llccccc|ccccc|c@{}}
\toprule
 & & \multicolumn{5}{c|}{\textbf{BCI Dataset} (65 species)} & \multicolumn{5}{c|}{\textbf{TBS Dataset} (157 species)} & \\
\cmidrule(lr){3-7}\cmidrule(lr){8-12}
\textbf{Family} & \textbf{Method} & Top-1 & mF1 & Head & Med. & Tail & Top-1 & mF1 & Head & Med. & Tail & Avg. rank \\
\midrule
\multicolumn{7}{l|}{\cellcolor{gray!15}\textit{Reference (BSM)}} & \multicolumn{5}{l|}{\cellcolor{gray!15}} & \cellcolor{gray!15} \\
 & Close-up teacher & 89.3 & 76.0 & 95.5 & 91.3 & 71.4 & 72.1 & 51.8 & 88.0 & 75.6 & 45.1 & -- \\
 & Student, no teacher & 83.7\std{0.6} & 64.9\std{1.0} & 93.4\std{1.0} & 86.1\std{1.5} & 58.5\std{1.1} & 60.8\std{0.8} & 34.9\std{0.8} & 85.4\std{0.8} & 58.0\std{2.9} & 27.3\std{0.7} & 10.2 \\
\multicolumn{7}{l|}{\cellcolor{gray!15}\textit{Labeled}} & \multicolumn{5}{l|}{\cellcolor{gray!15}} & \cellcolor{gray!15} \\
\multirow{4}{*}{\footnotesize\begin{tabular}[c]{@{}l@{}}Output\\transfer\end{tabular}} & Vanilla KD~\citep{hinton2015distilling} & 82.3\std{1.0} & 62.0\std{2.4} & 92.8\std{1.1} & 84.9\std{1.9} & 55.1\std{3.0} & 60.9\std{0.3} & 32.9\std{0.5} & 84.0\std{0.7} & 56.6\std{1.8} & 25.2\std{0.9} &  18.3 \\
 & DKD~\citep{zhao2022decoupled} & 81.9\std{1.1} & 62.2\std{2.2} & 92.2\std{1.7} & 84.9\std{1.3} & 55.4\std{2.5} & 61.0\std{1.0} & 33.5\std{1.4} & 84.7\std{0.3} & 57.8\std{1.1} & 25.7\std{1.7} &  16.0 \\
 & TCKD~\citep{zhao2022decoupled} & 82.0\std{0.5} & 60.7\std{1.7} & 93.0\std{1.6} & 86.0\std{0.4} & 53.2\std{2.1} & 60.2\std{0.6} & 32.9\std{1.0} & 84.3\std{0.5} & 56.6\std{1.9} & 25.1\std{1.4} &  18.8 \\
 & ZScoreKD~\citep{sun2024logit} & 82.0\std{0.4} & 60.8\std{1.3} & 92.6\std{0.8} & 84.8\std{0.9} & 53.5\std{1.6} & 61.2\std{0.9} & 33.4\std{1.4} & 84.1\std{0.8} & 57.0\std{1.7} & 25.6\std{1.8} &  18.4 \\
\cmidrule(lr){1-13}
\multirow{3}{*}{\footnotesize\begin{tabular}[c]{@{}l@{}}Logit\\relations\end{tabular}} & DIST~\citep{huang2022knowledge} & 81.8\std{0.2} & 58.3\std{0.8} & 90.7\std{1.1} & 85.7\std{1.4} & 50.4\std{1.3} & 60.7\std{0.8} & 31.9\std{0.9} & 81.7\std{0.6} & 56.5\std{1.5} & 24.1\std{1.0} &  21.6 \\
 & LDRLD~\citep{ldrld2025} & 82.0\std{0.9} & 62.7\std{1.9} & 92.5\std{1.3} & 84.8\std{1.4} & 56.0\std{2.1} & 60.6\std{0.9} & 33.4\std{1.2} & 84.6\std{0.5} & 56.4\std{0.7} & 25.6\std{1.6} &  17.8 \\
 & SKD~\citep{jeong2026streamlined} & 81.6\std{0.7} & 60.9\std{2.1} & 92.8\std{0.9} & 85.2\std{0.8} & 53.6\std{2.6} & 60.9\std{0.6} & 33.5\std{1.1} & 84.8\std{0.5} & 57.3\std{1.6} & 25.7\std{1.2} &  16.6 \\
\cmidrule(lr){1-13}
\multirow{2}{*}{\footnotesize\begin{tabular}[c]{@{}l@{}}Long\\tail\end{tabular}} & LTKD~\citep{kim2026distilling} & 82.5\std{0.3} & 62.4\std{0.9} & 93.1\std{0.9} & 84.2\std{0.4} & 55.7\std{1.2} & 60.2\std{0.8} & 32.0\std{1.5} & 84.1\std{0.4} & 55.7\std{0.4} & 24.1\std{1.9} &  19.3 \\
 & BKD~\citep{zhang2023balanced} & 64.0\std{0.7} & 57.5\std{1.4} & 68.8\std{0.7} & 83.9\std{0.9} & 51.4\std{1.7} & 50.1\std{1.0} & 32.3\std{1.0} & 64.2\std{0.5} & 55.9\std{1.7} & 25.8\std{0.9} &  23.4 \\
\cmidrule(lr){1-13}
\multirow{2}{*}{\footnotesize\begin{tabular}[c]{@{}l@{}}Representation\\transfer\end{tabular}} & FitNets~\citep{romero2015fitnets} & 83.8\std{1.2} & 64.5\std{1.8} & 93.5\std{0.7} & 86.4\std{1.7} & 58.0\std{2.1} & 60.9\std{1.4} & 34.8\std{2.0} & 85.3\std{0.8} & 57.5\std{1.7} & 27.2\std{2.1} &  10.2 \\
 & ReviewKD~\citep{chen2021reviewkd} & 82.3\std{0.4} & 63.1\std{1.0} & 93.1\std{1.1} & 85.1\std{0.9} & 56.5\std{1.3} & 60.1\std{0.8} & 31.9\std{1.0} & 83.1\std{0.9} & 55.5\std{2.1} & 24.2\std{1.1} &  18.8 \\
\cmidrule(lr){1-13}
\multirow{3}{*}{\footnotesize\begin{tabular}[c]{@{}l@{}}Similarity /\\relational\end{tabular}} & RKD~\citep{park2019relational} & 82.4\std{0.2} & 61.5\std{0.6} & 93.1\std{0.6} & 85.5\std{0.2} & 54.4\std{0.7} & 60.4\std{0.4} & 33.7\std{0.7} & \textbf{85.7\std{0.4}} & 55.3\std{1.2} & 26.2\std{0.7} &  15.3 \\
 & SPKD~\citep{tung2019similarity} & 83.9\std{0.8} & 65.6\std{1.5} & 93.6\std{1.2} & 86.5\std{1.0} & 59.3\std{1.9} & 60.8\std{0.8} & 34.2\std{1.1} & \underline{85.6\std{0.7}} & 57.1\std{1.7} & 26.5\std{1.1} &  9.8 \\
 & CORAL~\citep{sun2016deep} & 83.9\std{0.7} & 64.9\std{1.6} & 93.7\std{1.1} & 86.7\std{1.3} & 58.3\std{2.1} & 60.4\std{0.2} & 34.3\std{0.5} & 85.3\std{0.8} & 56.7\std{1.6} & 26.8\std{0.4} &  10.5 \\
\cmidrule(lr){1-13}
\multirow{1}{*}{\footnotesize\begin{tabular}[c]{@{}l@{}}Contrastive\end{tabular}} & CRD~\citep{tian2020contrastive} & 80.8\std{0.6} & 60.6\std{0.1} & 92.1\std{0.8} & 84.5\std{0.9} & 53.4\std{0.2} & 59.8\std{0.6} & 33.7\std{0.7} & 84.9\std{0.3} & 57.7\std{1.4} & 25.8\std{0.8} &  18.5 \\
\multicolumn{7}{l|}{\cellcolor{gray!15}\textit{Unlabeled}} & \multicolumn{5}{l|}{\cellcolor{gray!15}} & \cellcolor{gray!15} \\
 & Vanilla KD & 84.2\std{0.4} & 66.0\std{0.7} & 94.1\std{0.4} & 85.2\std{0.4} & 60.0\std{0.8} & 62.1\std{0.6} & 37.3\std{0.2} & 84.9\std{1.0} & 61.2\std{1.9} & 29.7\std{0.6} &  6.7 \\
\multicolumn{7}{l|}{\cellcolor{gray!15}\textit{Labeled + unlabeled}} & \multicolumn{5}{l|}{\cellcolor{gray!15}} & \cellcolor{gray!15} \\
\multirow{5}{*}{\footnotesize\begin{tabular}[c]{@{}l@{}}Hard\\(pseudo-labels)\end{tabular}} & Hard pseudo labels~\citep{lee2013pseudo} & 84.9\std{0.4} & 67.8\std{1.1} & 94.2\std{0.6} & 87.4\std{0.5} & 61.9\std{1.4} & 62.8\std{0.6} & 35.7\std{1.1} & 83.8\std{0.4} & 60.2\std{1.1} & 28.0\std{1.4} &  6.8 \\
 & FlexMatch~\citep{zhang2021flexmatch} & 83.5\std{0.4} & 65.3\std{1.6} & 93.5\std{0.9} & 85.0\std{0.3} & 59.2\std{2.0} & 62.4\std{1.2} & 36.9\std{1.3} & 85.2\std{0.7} & 60.3\std{2.0} & 29.3\std{1.3} &  8.3 \\
 & DARP~\citep{kim2020distribution} & 83.1\std{0.6} & 62.9\std{2.5} & 91.0\std{0.4} & 86.5\std{0.5} & 56.1\std{3.2} & 62.0\std{0.3} & 34.0\std{0.7} & 81.3\std{0.8} & 57.6\std{1.9} & 26.4\std{0.9} &  14.0 \\
 & CReST~\citep{wei2021crest} & 84.2\std{0.5} & 68.1\std{1.2} & 92.9\std{0.7} & \underline{87.7\std{0.9}} & 62.3\std{1.5} & 61.9\std{0.4} & 35.3\std{1.0} & 84.1\std{0.8} & 57.5\std{1.3} & 27.9\std{1.1} &  8.9 \\
 & Taylor CE~\citep{feng2021can} & 83.3\std{0.7} & 66.5\std{1.0} & 93.2\std{1.8} & 84.7\std{0.7} & 60.9\std{1.2} & 62.0\std{0.3} & 37.3\std{0.9} & 84.8\std{0.8} & 61.3\std{3.0} & 29.8\std{0.8} &  8.4 \\
\cmidrule(lr){1-13}
\multirow{4}{*}{\footnotesize\begin{tabular}[c]{@{}l@{}}Soft\end{tabular}} & Vanilla KD~\citep{hinton2015distilling} & \underline{85.3\std{0.5}} & 68.4\std{1.4} & \underline{94.4\std{0.7}} & 86.9\std{0.9} & 62.8\std{1.8} & 62.7\std{0.2} & \underline{37.5\std{0.6}} & 84.5\std{1.0} & \underline{61.5\std{0.6}} & \underline{30.0\std{0.9}} &  3.9 \\
 & Weighted~\citep{iliopoulos2022weighted} & \textbf{85.8\std{0.6}} & \underline{69.7\std{0.8}} & \textbf{94.7\std{0.8}} & \textbf{88.1\std{1.4}} & \underline{64.2\std{1.0}} & \underline{63.0\std{0.4}} & 36.9\std{0.2} & 84.5\std{0.8} & \underline{61.5\std{0.2}} & 29.2\std{0.3} &  \underline{3.7} \\
 & SLaM~\citep{kontonis2023slam} & 84.5\std{0.6} & 66.2\std{1.0} & 94.3\std{1.0} & 86.3\std{1.2} & 60.1\std{1.2} & 61.7\std{0.7} & 35.7\std{0.7} & 84.2\std{1.6} & 59.8\std{1.8} & 28.0\std{0.9} &  8.0 \\
 & Reliability KD (ours) & 83.4\std{1.0} & \textbf{70.5\std{0.8}} & 94.2\std{0.1} & 87.6\std{1.0} & \textbf{65.3\std{1.0}} & \textbf{63.1\std{0.6}} & \textbf{37.8\std{1.4}} & 84.6\std{0.3} & \textbf{61.8\std{1.1}} & \textbf{30.3\std{1.8}} &  \textbf{3.6} \\
\bottomrule
\end{tabular}%
}
\caption{\textbf{Cross-scale distillation benchmark.} Test top-1, macro-F1 and Head/Medium/Tail F1 (\%) of the BSM crown-view student at the best validation macro-F1 checkpoint (mean\std{\text{std}} over seeds). Student rows use the fixed BSM close-up teacher. Bold: best; underline: second best among students. Avg.\ rank: mean rank over the ten columnsall metrics excluding the teacher (lower is better; App.~\ref{supp:bench_hparams}). Bands group learning frameworks (Tab.~\ref{tab:regimes}); hard pseudo-labels use gate $c{=}0.7$ (App.~\ref{app:pseudo_gate}).}
\label{tab:benchmark}
\end{table*}

\subsection{Labeled Teacher}
\label{sec:res_labeled}

\paragraph{On labeled crowns, the teacher adds little and hurts rare species.}
Teacher outputs carry little beyond the known hard label plus memorization noise, so output-transfer methods end $2$-$7$ points below the student.
Feature- and similarity-matching methods (FitNets, SPKD, CORAL) tie with it but transfer nothing either.
This noise falls mostly on rare species: across methods, Head-F1 stays within $3$ points of the student while Tail-F1 spreads over $9$, as noise averages out over the many crowns of common species but shapes the few examples of rare ones.

\paragraph{Long-tailed distillation corrects a bias already removed.}
LTKD and BKD correct the Head bias transmitted through its soft targets, which BSM already mitigates in both teacher and student, so they bring no gain in our cross-scale setting.

\paragraph{Lower teacher memorization does not help.}
As a fine-tuned teacher gives near-one-hot targets on labeled crowns, we also distill from a linear-probe teacher, which cannot memorize yet still outperforms the student.
The student ends slightly worse in each pair, tracking its teacher’s quality (Tab.~\ref{tab:loss_grid}), so transfer must come from unlabeled crowns.

\subsection{Labeled and Unlabeled Teacher}
\label{sec:res_unlabeled}
\paragraph{Transfer happens on unlabeled crowns.}
Nine of the ten methods using the BCI unlabeled set outperform the student, DARP being the exception, and the same holds on TBS.
Unlike on labeled crowns, the teacher no longer repeats a known label (mean top-class probability $71.2\%$ vs. $96.6\%$; Tab.~\ref{tab:teacher_conf}): its output provides a species guess the student lacks, along with a ranking of confusable species. Combining both sets reaches $68.4{\pm}1.4$ (Fig. \ref{fig:ladder_bars}) ($+3.5$ over the student), although the terms are not additive: the labeled term costs $2.9$ alone yet adds $2.4$ on top of the unlabeled one, possibly because near-one-hot labeled targets form a minority of the signal with $1{,}753$ against $2{,}516$ crowns.

\paragraph{Soft targets beat hard pseudo-labels, especially with a weak teacher.} 
Soft and hard distillation are close on BCI, but soft wins by $1.8$ on TBS ($37.5$ vs. $35.7$; Tab.~\ref{tab:pseudo}): a hard label turns every wrong argmax into a full-strength error, whereas a soft target retains the other classes. Confidence gating cannot filter all errors, as on TBS Tail crowns the teacher is correct $48.5\%$ of the time while reporting $63.8\%$ confidence (Tab.~\ref{tab:teacher_conf}). On BCI, a basic gate dropping the least confident $40\%$ of unlabeled crowns raises hard labels from $65.8$ to $67.8$, but finer selection brings no further gain. Thus, FlexMatch lowers the threshold for classes the teacher is rarely sure about, keeping $95\%$ of the set including wrong labels, and DARP ($62.9{\pm}2.6$) aligns predictions with labeled class frequencies, which need not match the unlabeled ones. Soft targets require no such threshold.

\paragraph{Per-crown trust matters more than selection.} Mixing the student’s prediction into the target (SLaM, $66.2{\pm}1.0$) falls $2.2$ below Vanilla KD by pulling it toward the weaker model, whereas down-weighting likely wrong teacher labels (Weighted, $69.7{\pm}0.8$) improves on it by $1.3$. What matters is how far to trust the teacher on each crown, which our method extends by also using the student’s uncertainty.

\subsection{Reliability-Weighted Knowledge Distillation}
\label{sec:res_baseline}

\paragraph{Reliability weighting matches the best baseline and halves the Tail gap.}
On BCI, the gain over the BSM student grows toward rare species ($+0.8$, $+1.5$ and $+6.8$ on Head, Medium and Tail), closing $38\%$, $29\%$ and $53\%$ of each gap to the close-up teacher, and $5.6$ of the $11.1$ macro-F1 points overall. 
Our weight indeed focuses distillation on uncertain crowns, mostly Medium and Tail (Fig.~\ref{fig:reliability_weight_map}). Its $+0.8$ macro-F1 over Weighted lies within one standard deviation, and the three soft methods are within $0.3$ in average rank ($3.6$-$3.9$), indicating parity.
The two methods nonetheless differ: ours leads on the BCI Tail ($65.3$ vs. $64.2$), Weighted on top-1 ($85.8$ vs. $83.4$), dominated by common species. 
On TBS, where $88$ of $157$ species lack validation crowns (App.~\ref{app:species}), our method outperforms \textit{Weighted}, consistent with not fitting weights on a sparse validation set. 


\paragraph{Both signals direct distillation where the close-up helps most.}
The weight is the training-time counterpart of the routing result (Sec.~\ref{sec:signal_existence}). When the student is least certain on Medium and Tail crowns (mean $1{-}c_S$ of $0.40$ on both, vs. $0.28$ on Head), it receives most of the weight, leading gains on the Tail and none on Head relative to uniform weighting (Fig.~\ref{fig:reliability_weight_map}, App.~\ref{sec:method}).
Teacher confidence and student uncertainty alone improve macro-F1 by $0.7$ and $0.8$, against $1.4$ for their product (Tab.~\ref{tab:ablation_study}a, $\phi{=}0.1$): the two signals are complementary and best combined. Distillation also moves the student's last block toward the teacher's: same-depth linear CKA with the close-up model rises from $0.73$ to $0.80$, while earlier blocks are unchanged (Tab.~\ref{tab:cka_bsm}, App.~\ref{app:signal}).

\begin{table}[t]
\centering
\resizebox{0.35\textwidth}{!}{%
\begin{tabular}{@{}lc@{}}
\toprule
Crown-view model & CKA at block 12 \\
\midrule
CE reference & 0.30 \\
BSM reference & 0.73 \\
BSM distilled (Reliability KD) & 0.80 \\
\bottomrule
\end{tabular}
}

\caption{\textbf{Linear CKA} between close-up teacher and crown-view features at the last transformer block (BCI test).}
\label{tab:cka_bsm}
\end{table}

\paragraph{Higher gain when the unlabeled set is small.} With $1/4$ of the unlabeled set, we achieve $62.0$ vs.~$57.1$ for \textit{Weighted}, leading at every fraction (Fig.~\ref{fig:unlabeled_fraction}; cross-entropy student).

\paragraph{On TBS, gains are smaller as the teacher has less to teach.} 
Our method adds $2.9$ macro-F1 over the student, about a sixth of the gap to the teacher against half on BCI (Tab.~\ref{tab:benchmark}), and all methods using the unlabeled set lie within $2.5$ points, so using it matters more than how (Sec.~\ref{sec:res_unlabeled}). 
With $157$ species, $37$ of which have only one or two training crowns (App.~\ref{app:species}), the task on TBS is more difficult
($51.8$ against $76.0$ on BCI), leading to a teacher less confident on unlabeled crowns ($47.5\%$ against $71.2\%$; Tab.~\ref{tab:teacher_conf}, App.~\ref{app:pseudo_gate}), leaving less to distill per crown.

\section{Conclusion and Limitations}
\label{sec:conclusion}

We introduce \tropix, a benchmark for cross-scale distillation from close-up drone photographs to improve crown-view classification of tropical trees. 
We evaluate 35 different methods, finding that distillation on labeled data alone is ineffective,  but that  leveraging unlabeled cross-scale pairs markedly improves upon standard approaches.
  Significant room for improvement remains for rare species in the Tail of the distribution, though it is here that cross-scale transfer is most valuable. Our reliability-weighted distillation method, designed to improve Tail performance, matches or surpasses the highest-performing baselines, and on one subdataset it closes about half of the Tail gap to the teacher. 
We note several limitations in our work. 
Errors in crown segmentation~\citep{baudchon2026selvabox}, such as boundaries on tightly imbricated canopies, may propagate.
A single fixed teacher serves all student seeds, so reported variance excludes teacher variation. 
Small validation sets ($432$ crowns on BCI, $465$ crowns on TBS), especially for rare species, affects checkpoint and hyperparameter selection. Scale-aware active learning is a natural next step, with student errors and teacher confidence guiding which crowns to revisit for close-ups.

To our knowledge, \tropix is the first benchmark combining fine-grained classification, cross-scale distillation and a naturally long-tailed distribution.
Unlike synthetic downsampling or uniform viewpoints, it captures genuine gaps in physical scale and perspectives, challenging the vision community to transfer subtle cues across asymmetric modalities where labels are scarcest. 
We hope \tropix helps bring the close-up information to urgent problems in  environmental monitoring at scale.


\newpage
\section*{LLM Usage Statement}
The authors take full responsibility for all submitted content in this manuscript. Large Language Models (LLMs) and AI tools were used in a generative capacity for code and implementation, with all tool-generated work reviewed, edited, and approved by the authors. Additionally, AI tools were used in an assistive capacity to edit and refine author-produced writing, experimental analyses, and visual materials/figures. AI tools were not used for literature review and citations, dataset creation or annotation, or the development of research ideas, hypotheses, claims, or conclusions.

{
    \small
    \bibliographystyle{ieeenat_fullname}
    \bibliography{refs}
}

\clearpage
\setcounter{page}{1}
\newpage
\twocolumn[{
  \centering
  \Large
  \textbf{\thetitle}\\
  \vspace{0.5em}Supplementary Material \\
  \vspace{1.0em}
}]

\appendix

\addtocontents{toc}{\protect\setcounter{tocdepth}{2}}

\begingroup\makeatletter\small
\noindent\textbf{Contents}\par\vspace{2pt}
\@starttoc{toc}
\endgroup

\lockc{section}{1}\section{Related Methods}
\label{app:related}

Table~\ref{tab:directions} lists the families of methods we consider in the \tropix benchmark and how we explore them. 

\lockc{table}{8}\begin{table*}[t!]
\centering\small
\caption{\textbf{Families of methods included in the \tropix benchmark and how we explore them. 
} Families follow the left column of Table~\ref{tab:benchmark}.}
\label{tab:directions}
\begin{tabular}{@{}p{3.3cm}p{4.7cm}p{8.6cm}@{}}
\toprule
Family & Methods & What is the purpose of exploring these methods? \\
\midrule
Output transfer & Vanilla KD \citep{hinton2015distilling}, DKD, TCKD \citep{zhao2022decoupled}, ZScoreKD \citep{sun2024logit} & Whether the teacher's soft distribution transfers across non-nested views, and which part of it matters: target versus non-target classes (DKD, TCKD) or logit scale (ZScoreKD). \\
Logit relations & DIST \citep{huang2022knowledge}, SKD \citep{jeong2026streamlined}, LDRLD \citep{ldrld2025} & Whether relations among classes and crowns transfer better than exact logit values. \\
Long tail & LTKD \citep{kim2026distilling}, BKD \citep{zhang2023balanced} & Whether rebalancing the teacher's signal across head, medium and tail species helps the tail predictions. \\
Representation transfer & FitNets \citep{romero2015fitnets}, ReviewKD \citep{chen2021reviewkd} & Matching intermediate features without pixel correspondence between the views. \\
Similarity / relational & RKD \citep{park2019relational}, SPKD \citep{tung2019similarity}, CORAL \citep{sun2016deep} & Matching how crowns relate to each other, not their individual features: pairwise distances and angles (RKD), similarity matrices (SPKD) or feature covariances (CORAL), so no per-crown feature correspondence between the views is needed. \\
Contrastive & CRD \citep{tian2020contrastive} & Aligning the two views' representations with a contrastive objective, again without pixel correspondence. \\
Hard (pseudo-labels) & Confidence gate \citep{lee2013pseudo}, FlexMatch \citep{zhang2021flexmatch}, DARP \citep{kim2020distribution}, CReST \citep{wei2021crest}, Taylor CE \citep{feng2021can} & Which of the teacher's labels on the unlabeled set to keep (confidence, class-wise thresholds, distribution alignment, class-aware selection), or a bounded loss setup with a gate (Taylor CE). \\
Soft (unlabeled set) & Vanilla KD on the unlabeled set, \citet{iliopoulos2022weighted}, SLaM \citep{kontonis2023slam} & Distilling the teacher's soft targets on unlabeled close-ups, and mitigating the noise with per-crown weights or by mixing the student's prediction into the target. \\
\bottomrule
\end{tabular}
\end{table*}

\lockc{figure}{4}\begin{figure*}[t!]
  \centering
  \includegraphics[width=\linewidth]{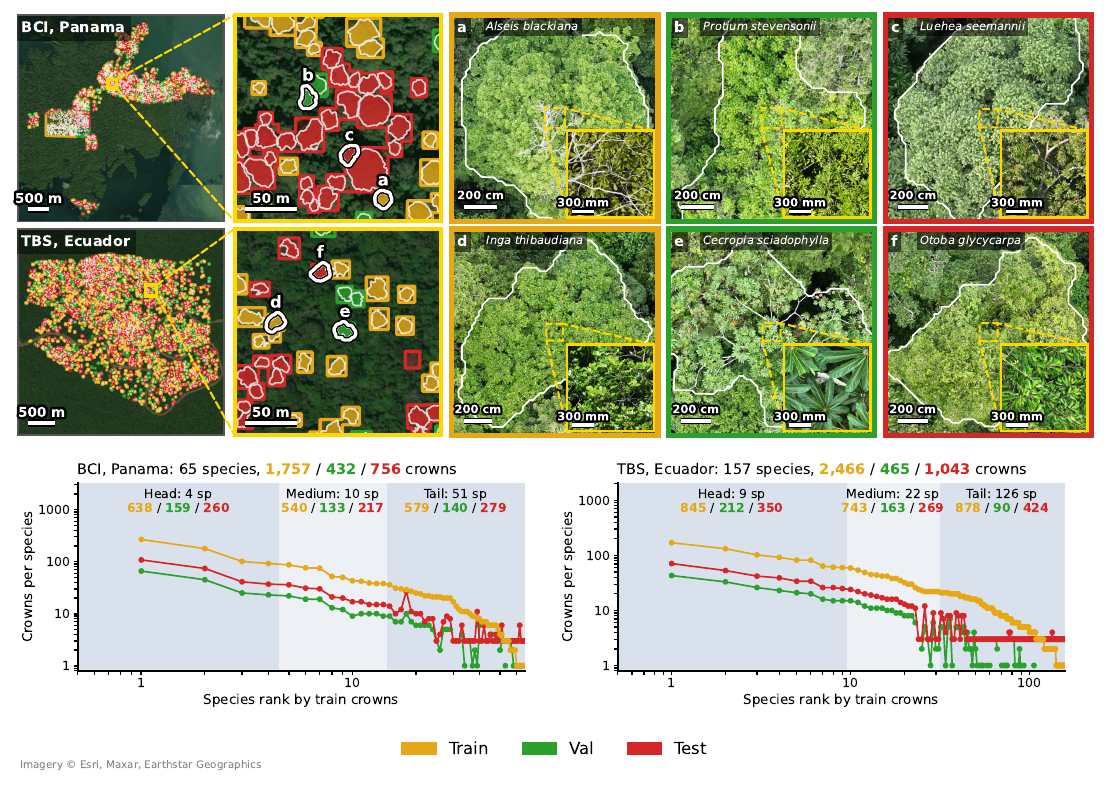}
  \caption{%
    \textbf{Dataset overview.}
    \emph{Top two rows:} BCI (Panama) and TBS (Ecuador). Each row shows all crowns coloured by split on a satellite basemap
    (bird's-eye view), a $200\,\text{m}$ zoom, and one train, validation and test crown (a--c, d--f) ringed in the zoom.
    Each example is a crown-view with its close-up as an inset; scale bars are in cm (crown-view) and mm (close-up).
    Boxes around crowns are their split's AOI clusters (train, validation and test);
    The yellow box on a crown-view marks the close-up footprint ($1.2\,\text{m}$) at its true relative size; its position is
    schematic (Section~\ref{sec:task_definition}).
    Examples are representative: for each split, the crown nearest the zoom centre with at least $80\%$ mask
    coverage.
    \emph{Bottom row:} crowns per species, with species ranked by train crowns (log--log), shaded into the Head, Medium and
    Tail groups of equal training mass (Section~\ref{sec:htm}). Each band gives its species count and train/val/test crowns.
    A species without validation crowns has no validation point.
    Imagery \textcopyright\ Esri, Maxar, Earthstar Geographics.
  }
  \label{fig:dataset_overview}
\end{figure*}

\lockc{section}{2}\section{Dataset Details}
\label{app:datasets}

Figure~\ref{fig:dataset_overview} gives an overview of both sites: the geospatial split, example crowns and the rank-abundance of species.

\begin{figure*}[t]
  \centering
  \includegraphics[width=\linewidth]{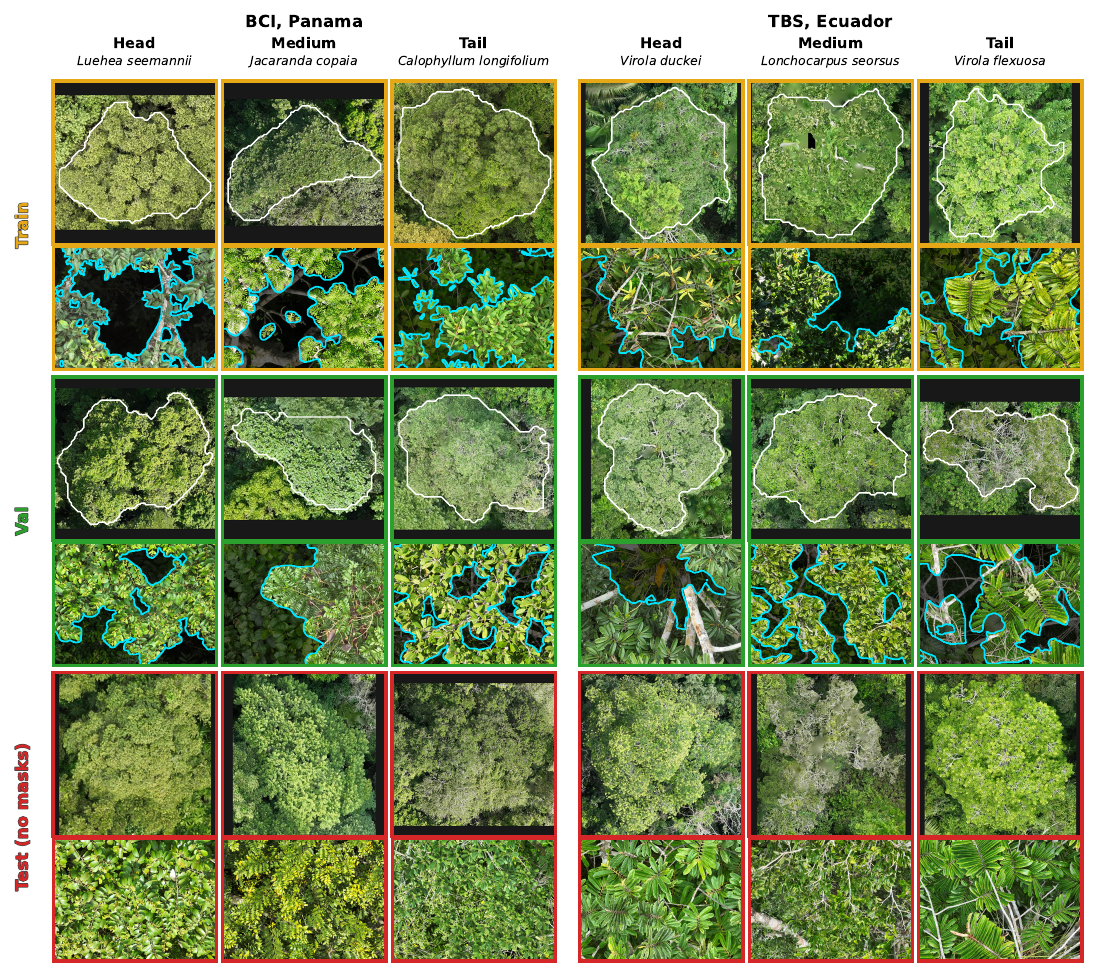}
  \caption{%
    \textbf{Paired crown-view images (top of each cell) and close-ups (bottom) from the BCI and TBS
    geospatial splits}: each row is one split (train, val, test) and each column
    one species, drawn at random from the Head, Medium and Tail group of the site among
    species with a qualifying crown in all three partitions. The crown shown in each cell
    is also random (fixed seed): in train and val among crowns whose mask keeps $50$--$80\%$ of the
    close-up, so that the masked-out region is clearly visible, in test among those keeping at least $80\%$. Crown-view images are the raw crop with the
    surrounding canopy context intact, as trained on, padded to a square (dark bars);
    close-ups are shown whole. In train and val the white outline marks the labeled
    crown polygon (crown-view) and the cyan outline the boundary of the close-up mask; test crowns are shown without masks.
  }
  \label{fig:split_chips}
\end{figure*}

Figure~\ref{fig:split_chips} shows, at both sites, one Head, one Medium and one Tail
species, each as a crown-view paired with its close-up in the train, validation and
test partitions of the geospatial split.
Table~\ref{tab:tile_counts} gives the number of crowns and of $336\,\text{px}$ tiles in each partition.

\lockc{table}{9}\begin{table}[t]
\centering\footnotesize
\setlength{\tabcolsep}{4pt}
\begin{tabular}{@{}llrrr@{}}
\toprule
Site & Split & Crowns & Tiles (all) & Tiles ($\geq30\%$ mask) \\
\midrule
BCI & Train & $1{,}757$ & $47{,}264$ & $42{,}072$ \\
    & Val   & $432$     & $11{,}952$ & $10{,}634$ \\
    & Test  & $756$     & $20{,}931$ & $18{,}567$ \\
\midrule
TBS & Train & $2{,}466$ & $54{,}898$ & $48{,}831$ \\
    & Val   & $465$     & $10{,}579$ & $9{,}474$ \\
    & Test  & $1{,}043$ & $22{,}817$ & $20{,}316$ \\
\bottomrule
\end{tabular}
\caption{\textbf{Crowns and tiles per partition} of the geospatial split (crown-view, $336\,\text{px}$ sliding-window tiles, $0.50$ stride overlap). \emph{All} counts every tile of the grid, which is what evaluation without a pixel mask uses; $\geq30\%$ mask keeps the tiles whose surface overlaps the crown mask by at least $30\%$, the set of tiles training draws from ($8$ tiles per crown per epoch, with replacement).}
\label{tab:tile_counts}
\end{table}

\lockc{figure}{5}

\lockc{subsection}{1}\subsection{Per-Species Class Counts}
\label{app:species}

Tables~\ref{tab:species_bci} and~\ref{tab:species_tbs} list every species of BCI and TBS.

\lockc{table}{10}\begin{table*}[!t]
\centering\scriptsize\setlength{\tabcolsep}{2.5pt}
\caption{\textbf{BCI: crowns per species.} All 65 species ranked by training crowns, with the train/validation/test crowns of the geospatial split (total = train + val + test). Groups by equal training mass (Section~\ref{sec:htm}): Head: ranks 1-4 (36.3\% of train crowns); Medium: ranks 5-14 (30.7\% of train crowns); Tail: ranks 15-65 (33.0\% of train crowns). Totals: 1,757 / 432 / 756 train/val/test crowns.}\label{tab:species_bci}
\vspace{1.5mm}
\ShrinkToFit{%
\begin{tabular}{@{}r|lrrr@{\hspace{6pt}}|@{\hspace{6pt}}r|lrrr@{\hspace{6pt}}|@{\hspace{6pt}}r|lrrr@{}}
\toprule
\# & Species & Train & Val & Test & \# & Species & Train & Val & Test & \# & Species & Train & Val & Test \\
\midrule
1 & \textit{Anacardium excelsum} & 267 & 66 & 108 & 23 & \textit{Spondias mombin} & 22 & 6 & 7 & 45 & \textit{Ficus obtusifolia} & 6 & 3 & 4 \\
2 & \textit{Dipteryx oleifera} & 178 & 45 & 74 & 24 & \textit{Calophyllum longifolium} & 21 & 5 & 8 & 46 & \textit{Spondias radlkoferi} & 6 & 4 & 3 \\
3 & \textit{Luehea seemannii} & 101 & 25 & 41 & 25 & \textit{Guatteria lucens} & 21 & 2 & 4 & 47 & \textit{Guapira myrtiflora} & 6 & 0 & 3 \\
4 & \textit{Hieronyma alchorneoides} & 92 & 23 & 37 & 26 & \textit{Platypodium elegans} & 21 & 3 & 3 & 48 & \textit{Sloanea terniflora} & 6 & 0 & 3 \\
5 & \textit{Prioria copaifera} & 87 & 22 & 36 & 27 & \textit{Brosimum alicastrum} & 20 & 5 & 9 & 49 & \textit{Nectandra lineata} & 5 & 0 & 3 \\
6 & \textit{Hura crepitans} & 76 & 19 & 31 & 28 & \textit{Cecropia insignis} & 20 & 5 & 8 & 50 & \textit{Trichilia tuberculata} & 4 & 3 & 6 \\
7 & \textit{Jacaranda copaia} & 75 & 19 & 30 & 29 & \textit{Aspidosperma desmanthum} & 20 & 5 & 7 & 51 & \textit{Inga marginata} & 4 & 2 & 4 \\
8 & \textit{Virola surinamensis} & 52 & 13 & 21 & 30 & \textit{Chrysophyllum cainito} & 17 & 0 & 3 & 52 & \textit{Trattinnickia aspera} & 3 & 1 & 3 \\
9 & \textit{Pseudobombax septenatum} & 50 & 12 & 20 & 31 & \textit{Ochroma pyramidale} & 14 & 3 & 3 & 53 & \textit{Aiouea montana} & 3 & 0 & 3 \\
10 & \textit{Alseis blackiana} & 43 & 9 & 17 & 32 & \textit{Terminalia oblonga} & 12 & 0 & 3 & 54 & \textit{Ficus costaricana} & 3 & 0 & 3 \\
11 & \textit{Sterculia apetala} & 42 & 10 & 17 & 33 & \textit{Pouteria reticulata} & 11 & 4 & 6 & 55 & \textit{Sapium glandulosum} & 3 & 0 & 3 \\
12 & \textit{Apeiba membranacea} & 39 & 10 & 15 & 34 & \textit{Gustavia superba} & 11 & 1 & 3 & 56 & \textit{Astrocaryum standleyanum} & 2 & 3 & 3 \\
13 & \textit{Terminalia amazonia} & 38 & 10 & 15 & 35 & \textit{Attalea butyracea} & 11 & 0 & 3 & 57 & \textit{Cordia alliodora} & 2 & 2 & 3 \\
14 & \textit{Tachigali panamensis} & 38 & 9 & 15 & 36 & \textit{Ficus insipida} & 10 & 3 & 3 & 58 & \textit{Celtis schippii} & 2 & 1 & 3 \\
15 & \textit{Protium stevensonii} & 36 & 9 & 14 & 37 & \textit{Apeiba tibourbou} & 9 & 2 & 3 & 59 & \textit{Pouteria stipitata} & 2 & 0 & 3 \\
16 & \textit{Zanthoxylum ekmanii} & 31 & 7 & 10 & 38 & \textit{Protium tenuifolium} & 9 & 1 & 3 & 60 & \textit{Hymenaea courbaril} & 1 & 1 & 6 \\
17 & \textit{Handroanthus guayacan} & 30 & 7 & 12 & 39 & \textit{Beilschmiedia tovarensis} & 8 & 1 & 11 & 61 & \textit{Genipa americana} & 1 & 1 & 3 \\
18 & \textit{Quararibea stenophylla} & 29 & 10 & 27 & 40 & \textit{Guazuma ulmifolia} & 8 & 6 & 3 & 62 & \textit{Hiraea grandifolia} & 1 & 1 & 3 \\
19 & \textit{Ceiba pentandra} & 27 & 7 & 11 & 41 & \textit{Poulsenia armata} & 7 & 0 & 6 & 63 & \textit{Ocotea puberula} & 1 & 1 & 3 \\
20 & \textit{Astronium graveolens} & 25 & 6 & 10 & 42 & \textit{Vatairea erythrocarpa} & 7 & 3 & 3 & 64 & \textit{Oenocarpus mapora} & 1 & 0 & 3 \\
21 & \textit{Tabebuia rosea} & 24 & 6 & 10 & 43 & \textit{Miconia argentea} & 7 & 0 & 3 & 65 & \textit{Protium panamense} & 1 & 0 & 3 \\
22 & \textit{Simarouba amara} & 22 & 6 & 8 & 44 & \textit{Cavanillesia platanifolia} & 6 & 4 & 4 &  & & & &  \\
\bottomrule
\end{tabular}%
}
\end{table*}

\lockc{table}{11}\begin{table*}[!t]
\centering\scriptsize\setlength{\tabcolsep}{2.5pt}
\caption{\textbf{TBS: crowns per species.} All 157 species ranked by training crowns, with the train/validation/test crowns of the geospatial split (total = train + val + test). Groups by equal training mass (Section~\ref{sec:htm}): Head: ranks 1-9 (34.3\% of train crowns); Medium: ranks 10-31 (30.1\% of train crowns); Tail: ranks 32-157 (35.6\% of train crowns). Totals: 2,466 / 465 / 1,043 train/val/test crowns.}\label{tab:species_tbs}
\vspace{1.5mm}
\ShrinkToFit{%
\begin{tabular}{@{}r|lrrr@{\hspace{6pt}}|@{\hspace{6pt}}r|lrrr@{\hspace{6pt}}|@{\hspace{6pt}}r|lrrr@{}}
\toprule
\# & Species & Train & Val & Test & \# & Species & Train & Val & Test & \# & Species & Train & Val & Test \\
\midrule
1 & \textit{Parkia multijuga} & 170 & 43 & 71 & 54 & \textit{Euterpe precatoria} & 13 & 1 & 3 & 107 & \textit{Protium sagotianum} & 4 & 0 & 3 \\
2 & \textit{Otoba glycycarpa} & 132 & 33 & 53 & 55 & \textit{Poulsenia armata} & 13 & 1 & 3 & 108 & \textit{Terminalia grandis} & 4 & 0 & 3 \\
3 & \textit{Cecropia sciadophylla} & 102 & 26 & 42 & 56 & \textit{Hieronyma alchorneoides} & 12 & 0 & 3 & 109 & \textit{Alseis lugonis} & 3 & 0 & 3 \\
4 & \textit{Inga oerstediana} & 92 & 23 & 39 & 57 & \textit{Inga laevigata} & 12 & 0 & 3 & 110 & \textit{Couroupita guianensis} & 3 & 0 & 3 \\
5 & \textit{Iriartea deltoidea} & 82 & 21 & 34 & 58 & \textit{Inga spectabilis} & 11 & 1 & 3 & 111 & \textit{Drypetes variabilis} & 3 & 0 & 3 \\
6 & \textit{Astrocaryum chambira} & 82 & 20 & 34 & 59 & \textit{Ochroma pyramidale} & 11 & 1 & 3 & 112 & \textit{Inga marginata} & 3 & 0 & 3 \\
7 & \textit{Cedrelinga cateniformis} & 64 & 16 & 26 & 60 & \textit{Celtis schippii} & 11 & 0 & 3 & 113 & \textit{Inga ruiziana} & 3 & 0 & 3 \\
8 & \textit{Oenocarpus bataua} & 61 & 15 & 26 & 61 & \textit{Inga alba} & 11 & 0 & 3 & 114 & \textit{Jacaratia digitata} & 3 & 0 & 3 \\
9 & \textit{Virola duckei} & 60 & 15 & 25 & 62 & \textit{Inga thibaudiana thibaudiana} & 11 & 0 & 3 & 115 & \textit{Perebea angustifolia} & 3 & 0 & 3 \\
10 & \textit{Pseudopiptadenia suaveolens} & 59 & 15 & 24 & 63 & \textit{Ficus gomelleira} & 10 & 0 & 3 & 116 & \textit{Pouteria rostrata} & 3 & 0 & 3 \\
11 & \textit{Pourouma bicolor} & 54 & 14 & 22 & 64 & \textit{Cecropia membranacea} & 9 & 3 & 3 & 117 & \textit{Pouteria vernicosa} & 3 & 0 & 3 \\
12 & \textit{Jacaranda copaia} & 49 & 12 & 20 & 65 & \textit{Wittmackanthus stanleyanus} & 9 & 2 & 3 & 118 & \textit{Socratea exorrhiza} & 3 & 0 & 3 \\
13 & \textit{Ceiba pentandra} & 45 & 11 & 19 & 66 & \textit{Inga alata} & 9 & 0 & 3 & 119 & \textit{Vataireopsis iglesiasii} & 3 & 0 & 3 \\
14 & \textit{Lonchocarpus seorsus} & 44 & 11 & 18 & 67 & \textit{Mollia gracilis} & 9 & 0 & 3 & 120 & \textit{Vitex schunkei} & 3 & 0 & 3 \\
15 & \textit{Apeiba membranacea} & 42 & 11 & 17 & 68 & \textit{Piptadenia pteroclada} & 9 & 0 & 3 & 121 & \textit{Inga cayennensis} & 2 & 0 & 4 \\
16 & \textit{Hymenaea oblongifolia} & 42 & 10 & 16 & 69 & \textit{Otoba parvifolia} & 8 & 1 & 3 & 122 & \textit{Aspidosperma darienense} & 2 & 0 & 3 \\
17 & \textit{Attalea butyracea} & 38 & 10 & 16 & 70 & \textit{Trattinnickia boliviana} & 8 & 1 & 3 & 123 & \textit{Attalea maripa} & 2 & 0 & 3 \\
18 & \textit{Cecropia herthae} & 38 & 9 & 16 & 71 & \textit{Virola elongata} & 8 & 1 & 3 & 124 & \textit{Brosimum acutifolium} & 2 & 0 & 3 \\
19 & \textit{Sterculia colombiana} & 35 & 9 & 14 & 72 & \textit{Eschweilera bracteosa} & 8 & 0 & 3 & 125 & \textit{Calliandra trinervia carbonaria} & 2 & 0 & 3 \\
20 & \textit{Pourouma minor} & 32 & 8 & 13 & 73 & \textit{Microdesmia arborea} & 8 & 0 & 3 & 126 & \textit{Cordia chamissoniana} & 2 & 0 & 3 \\
21 & \textit{Eschweilera coriacea} & 30 & 8 & 12 & 74 & \textit{Sloanea fragrans} & 8 & 0 & 3 & 127 & \textit{Cupania cinerea} & 2 & 0 & 3 \\
22 & \textit{Inga laurina} & 30 & 8 & 12 & 75 & \textit{Inga acreana} & 7 & 1 & 3 & 128 & \textit{Dussia tessmannii} & 2 & 0 & 3 \\
23 & \textit{Dialium guianense} & 26 & 6 & 11 & 76 & \textit{Perebea guianensis} & 7 & 0 & 4 & 129 & \textit{Erisma uncinatum} & 2 & 0 & 3 \\
24 & \textit{Pterocarpus rohrii} & 24 & 0 & 3 & 77 & \textit{Virola dixonii} & 7 & 0 & 4 & 130 & \textit{Eschweilera rufifolia} & 2 & 0 & 3 \\
25 & \textit{Luehea cymulosa} & 23 & 2 & 3 & 78 & \textit{Brosimum utile ovatifolium} & 7 & 0 & 3 & 131 & \textit{Huertea glandulosa} & 2 & 0 & 3 \\
26 & \textit{Cecropia ficifolia} & 22 & 5 & 12 & 79 & \textit{Sterculia apetala} & 7 & 0 & 3 & 132 & \textit{Inga brachyrhachis} & 2 & 0 & 3 \\
27 & \textit{Coussapoa orthoneura} & 22 & 6 & 9 & 80 & \textit{Annona papilionella} & 6 & 3 & 3 & 133 & \textit{Inga ilta} & 2 & 0 & 3 \\
28 & \textit{Eschweilera gigantea} & 22 & 3 & 3 & 81 & \textit{Cabralea canjerana} & 6 & 3 & 3 & 134 & \textit{Naucleopsis krukovii} & 2 & 0 & 3 \\
29 & \textit{Clarisia racemosa} & 22 & 2 & 3 & 82 & \textit{Eriotheca globosa} & 6 & 1 & 3 & 135 & \textit{Ormosia elata} & 2 & 0 & 3 \\
30 & \textit{Qualea paraensis} & 22 & 2 & 3 & 83 & \textit{Ormosia amazonica} & 6 & 1 & 3 & 136 & \textit{Prunus debilis} & 2 & 0 & 3 \\
31 & \textit{Inga kursarii} & 22 & 1 & 3 & 84 & \textit{Pseudolmedia laevigata} & 6 & 1 & 3 & 137 & \textit{Pseudolmedia macrophylla} & 2 & 0 & 3 \\
32 & \textit{Ceiba samauma} & 21 & 5 & 9 & 85 & \textit{Castilla ulei} & 6 & 0 & 3 & 138 & \textit{Rhodostemonodaphne kunthiana} & 2 & 0 & 3 \\
33 & \textit{Parkia velutina} & 21 & 5 & 8 & 86 & \textit{Dipteryx micrantha} & 6 & 0 & 3 & 139 & \textit{Sterculia frondosa} & 2 & 0 & 3 \\
34 & \textit{Didymopanax morototoni} & 21 & 5 & 7 & 87 & \textit{Sterculia apeibophylla} & 6 & 0 & 3 & 140 & \textit{Swartzia trianae} & 2 & 0 & 3 \\
35 & \textit{Schizolobium parahyba} & 21 & 1 & 4 & 88 & \textit{Solanum kioniotrichum} & 5 & 2 & 3 & 141 & \textit{Apeiba tibourbou} & 1 & 0 & 3 \\
36 & \textit{Spondias mombin} & 20 & 7 & 8 & 89 & \textit{Elaeoluma glabrescens} & 5 & 1 & 3 & 142 & \textit{Aspidosperma megalocarpon} & 1 & 0 & 3 \\
37 & \textit{Virola flexuosa} & 20 & 5 & 9 & 90 & \textit{Jupunba trapezifolia micradenia} & 5 & 1 & 3 & 143 & \textit{Brosimum potabile} & 1 & 0 & 3 \\
38 & \textit{Pourouma guianensis} & 20 & 5 & 8 & 91 & \textit{Vochysia braceliniae} & 5 & 1 & 3 & 144 & \textit{Calophyllum brasiliense} & 1 & 0 & 3 \\
39 & \textit{Matisia cordata} & 20 & 1 & 3 & 92 & \textit{Brosimum lactescens} & 5 & 0 & 3 & 145 & \textit{Chimarrhis glabriflora} & 1 & 0 & 3 \\
40 & \textit{Astrocaryum urostachys} & 20 & 0 & 3 & 93 & \textit{Cathedra acuminata} & 5 & 0 & 3 & 146 & \textit{Ficus nymphaeifolia} & 1 & 0 & 3 \\
41 & \textit{Cedrela odorata} & 18 & 5 & 8 & 94 & \textit{Hydrochorea corymbosa} & 5 & 0 & 3 & 147 & \textit{Helicostylis tomentosa} & 1 & 0 & 3 \\
42 & \textit{Pseudolmedia laevis} & 18 & 4 & 8 & 95 & \textit{Macrolobium acaciifolium} & 5 & 0 & 3 & 148 & \textit{Himatanthus articulatus} & 1 & 0 & 3 \\
43 & \textit{Guarea gomma} & 18 & 0 & 3 & 96 & \textit{Osteophloeum platyspermum} & 5 & 0 & 3 & 149 & \textit{Inga edulis} & 1 & 0 & 3 \\
44 & \textit{Guarea purusana} & 17 & 4 & 3 & 97 & \textit{Pseudomalmea diclina} & 5 & 0 & 3 & 150 & \textit{Iryanthera grandis} & 1 & 0 & 3 \\
45 & \textit{Tapirira guianensis} & 17 & 2 & 4 & 98 & \textit{Trichilia solitudinis} & 5 & 0 & 3 & 151 & \textit{Laxoplumeria tessmannii} & 1 & 0 & 3 \\
46 & \textit{Parkia nitida} & 17 & 2 & 3 & 99 & \textit{Triplaris dugandii} & 5 & 0 & 3 & 152 & \textit{Licania urceolaris} & 1 & 0 & 3 \\
47 & \textit{Simarouba amara} & 16 & 4 & 3 & 100 & \textit{Caryodendron orinocense} & 4 & 1 & 3 & 153 & \textit{Macrolobium angustifolium} & 1 & 0 & 3 \\
48 & \textit{Parkia balslevii} & 16 & 2 & 3 & 101 & \textit{Ampelocera edentula} & 4 & 0 & 3 & 154 & \textit{Ocotea tessmannii} & 1 & 0 & 3 \\
49 & \textit{Sarcomphalus cinnamomum} & 16 & 2 & 3 & 102 & \textit{Couratari guianensis} & 4 & 0 & 3 & 155 & \textit{Ormosia paraensis} & 1 & 0 & 3 \\
50 & \textit{Pourouma tomentosa tomentosa} & 16 & 1 & 3 & 103 & \textit{Dendropanax arboreus} & 4 & 0 & 3 & 156 & \textit{Tapura juruana} & 1 & 0 & 3 \\
51 & \textit{Guatteria modesta} & 15 & 1 & 3 & 104 & \textit{Guatteria asplundiana} & 4 & 0 & 3 & 157 & \textit{Virola peruviana} & 1 & 0 & 3 \\
52 & \textit{Rauvolfia praecox} & 15 & 1 & 3 & 105 & \textit{Ocotea floribunda} & 4 & 0 & 3 &  & & & &  \\
53 & \textit{Virola pavonis} & 15 & 0 & 3 & 106 & \textit{Protium nodulosum} & 4 & 0 & 3 &  & & & &  \\
\bottomrule
\end{tabular}%
}
\end{table*}

\lockc{subsection}{2}\subsection{Data and Code Release}
\label{app:release}
\paragraph{Data.} Both ML-ready datasets based on raw data \citep{raw_data} are released as Parquet shards on the Hugging Face Hub (anonymized for review: \url{https://huggingface.co/datasets/anon567473/tropix}) under CC BY 4.0. 
\paragraph{Code.} The code will be released upon acceptance. 

\lockc{section}{3}\section{Geospatial Split Details}
\label{app:split}

This section details the allocation method summarized in Section~\ref{sec:split}. Let $\mathcal{C}$ be the set of spatial clusters, $\mathcal{P}$ the set of evaluated species (those with enough crowns to meet the species floors below, after the infeasible-species step at the end of this section) and $\mathcal{S}=\{\text{train},\text{val},\text{test}\}$ the set of splits, with target split ratios $r_{\text{train}}=0.60$, $r_{\text{val}}=0.15$ and $r_{\text{test}}=0.25$ (written $r_s$). Let $n_{c,p}$ be the number of crowns of species $p\in\mathcal{P}$ in cluster $c\in\mathcal{C}$, $\bar n_{p,s}$ the number of crowns of species $p$ already fixed to split $s$ (nonzero only inside the fixed region at BCI, see below), and $n_p=\sum_{c\in\mathcal{C}}n_{c,p}+\sum_{s\in\mathcal{S}}\bar n_{p,s}$ the total number of crowns of species $p$. Clusters are allocated to splits with a Mixed-Integer Linear Program, solved with CBC branch-and-cut~\citep{forrest2005cbc} (60\,s limit, $1\%$ gap). Let $x_{c,s}\in\{0,1\}$ be $1$ if cluster $c$ is assigned to split $s$. The hard constraints are:
\begin{itemize}[noitemsep, topsep=2pt, leftmargin=*]
    \item \textbf{Disjoint assignment:} every cluster is assigned to exactly one split, $\sum_{s\in\mathcal{S}} x_{c,s}=1$ for all $c\in\mathcal{C}$.
    \item \textbf{Global proportions:} total crown counts match the target ratios $60\%/15\%/25\%$ within $\pm2.2\%$.
    \item \textbf{Species floors:} every evaluated species has at least one training crown and three test crowns. No floor is set for validation, which favours robust test statistics and training data for rare species.
\end{itemize}
To balance species abundance within this spatial limit, we measure how far each species is from its target split share by the relative deviation
\begin{equation}
    d_{p,s}=\frac{\big|\bar n_{p,s}+\sum_{c\in\mathcal{C}} x_{c,s}\,n_{c,p}-r_s\,n_p\big|}{r_s\,n_p},
\end{equation}
where $r_s\,n_p$ is the number of crowns of species $p$ that split $s$ should receive. Let $w_p=n_p\big/\sum_{p'\in\mathcal{P}}n_{p'}$ be the share of all crowns that belong to species $p$ (the index $p'$ runs over all species, so $w_p$ is normalized over $\mathcal{P}$), and $\mathcal{P}_{30}=\{p\in\mathcal{P}:n_p\ge30\}$ the well-sampled species. The objective minimizes the largest relative deviation of any species plus an abundance-weighted sum of deviations over the well-sampled species:
\begin{equation}
    \min_{\mathbf{x}}\;\underbrace{\max_{p\in\mathcal{P},\,s\in\mathcal{S}}\,d_{p,s}}_{\text{worst species}}\;+\;\underbrace{\sum_{p\in\mathcal{P}_{30}} w_p\sum_{s\in\mathcal{S}} d_{p,s}}_{\text{abundance-weighted}}.
    \label{eq:milp_obj}
\end{equation}
The maximum and the absolute values are linearized with auxiliary variables.


\paragraph{Infeasible species.} When the floors cannot all be met (e.g. all crowns of a rare species lie in one cluster) a greedy fallback drops the fewest species with $n_p<7$ until the program is feasible; species with $n_p\ge7$ are never dropped.

\paragraph{Fixed region at BCI.} On BCI, the splits inside the 50-ha plot are already fixed, and the program allocates the remaining clusters only.

\lockc{section}{4}\section{Signal Analysis Protocols}
\label{app:signal}

\paragraph{Routing diagnostic.}  We perform an analysis to understand how close-ups can help if it was available in test for highly uncertain crowns. We rank the crowns by crown-view student's uncertainty $u_i=1-\max_c\bar p_{i,c}$ (mean-softmax over tiles, App. \ref{sec:bench_aggregation}), and the top fraction $f$ of uncertain crowns have their predictions replaced by the close-up model (hard routing); random routing replaces the same number of crowns at random. This is a diagnostic: deployment stays crown-view only, and the benchmark findings do not depend on it. The reference weighting of Appendix~\ref{sec:method} uses a similar idea at training time.

\lockc{table}{12}\begin{table}[t]
\centering\footnotesize
\setlength{\tabcolsep}{2.5pt}
\begin{tabular}{@{}lccccc@{}}
\toprule
Close-ups & Macro-F1 & Tail & Rand. & Rand. Tail & Gap rec. \\
\midrule
0\% (none)    & 60.2 & 52.9 & --   & --   & 0.00 \\
10\%                    & 67.1 & 61.2 & 60.3 & 52.9 & 0.49 \\
20\%                    & 72.5 & 67.5 & 61.9 & 54.9 & 0.87 \\
30\%                    & 73.9 & 69.2 & 63.5 & 56.8 & 0.97 \\
50\%                    & 74.5 & 69.8 & 66.5 & 60.3 & 1.02 \\
100\% (oracle) & 74.3 & 69.4 & --   & --   & 1.00 \\
\bottomrule
\end{tabular}
\caption{\textbf{Test-time routing of close-ups to the most uncertain crowns of the crown-view student} (BCI test crowns, $N=756$, 5 seeds). Both the crown-view and the close-up models are fine-tuned with standard cross-entropy, so the routing reflects raw uncertainty rather than one shifted by a class prior, the same models as the fine-tuned rows of Table~\ref{tab:signal_gap}; the 0\% and 100\% rows are the Standard CE rows of Table~\ref{tab:lt_baselines_full}. \emph{Rand.} routes the same fraction at random; \emph{Gap rec.} is the macro-F1 gain over crown-view only as a fraction of the full close-up gain, computed from these two rows.}
\label{tab:ask_curve}
\end{table}

\paragraph{Predictability test.} We fit ridge regressors in both directions on fine-tuned embeddings of the training crowns, crown-view $\to$ close-up and close-up $\to$ crown-view, with the ridge penalty chosen on validation. Each view is only partly predictable from the other ($R^2{=}0.61$ and $0.58$), and only $0.41$ on Tail species in both directions (Tab.~\ref{tab:predictability}), where close-ups help most. The predicted close-up embeddings score $58.0$ macro-F1, below the crown-view model ($60.2$) and far below the close-up model ($74.3$) (Table \ref{tab:signal_gap}). This result makes it clear that approaches that regress, hallucinate or align close-up features from crown-view features, such as feature-matching distillation or predicting the close-up embedding at test time, is not promising.

\paragraph{Feature similarity.} For each of the 12 transformer blocks, we take the CLS token of fully fine-tuned DINOv3 ViT-B/16 encoders, averaged over the sliding-window tiles of each crown, and compute linear CKA~\citep{kornblith2019similarity} between the close-up and the crown-view model at the same block, on the $756$ BCI test crowns.  Table~\ref{tab:cka_bsm} reports the result.

\begin{figure}[t]
\centering
\includegraphics[width=0.85\linewidth]{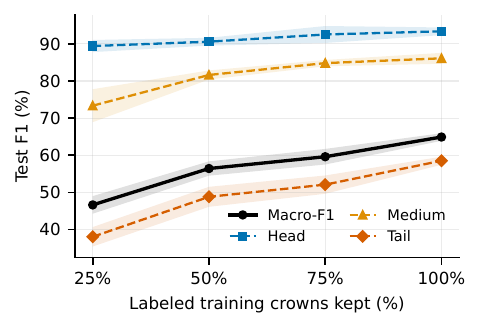}
\caption{\textbf{Test macro-F1 and Head/Medium/Tail F1 against the fraction of labeled training set} (BSM student, mean$\pm$std over 5 seeds; the 100\% point is the BSM baseline of Table~\ref{tab:lt_baselines_full}).}
\label{fig:data_curve}
\end{figure}

\paragraph{Is the crown-view limited by data?}\label{app:data_curve}
To separate what the crown pixels show from how many labeled crowns the model sees, we train the crown-view student with balanced-softmax (BSM) on a per-species fraction of the training crowns (at least one per species; each seed draws its own subset) and score it on the full BCI test split (Table~\ref{tab:data_curve}, Figure~\ref{fig:data_curve}). Head, Medium and Tail are defined from the full training counts. Macro-F1 has not levelled off: the last quarter adds $5.3$ macro-F1 points and $6.4$ Tail points, so the student is limited by the number of labeled examples of rare species, not only by the crown pixels. A transfer method that adds usable training examples should be helpful. 

\lockc{table}{13}\begin{table}[t]
\centering\small
\ShrinkToFit{%
\begin{tabular}{@{}lrrrrr@{}}
\toprule
Crowns kept (train H/M/T) & Top-1 & Macro-F1 & Head & Medium & Tail \\
\midrule
25\% (159/135/156) & 72.0\std{1.8} & 46.6\std{2.4} & 89.4\std{1.6} & 73.4\std{4.4} & 38.0\std{2.6} \\
50\% (319/269/294) & 78.6\std{1.1} & 56.4\std{1.9} & 90.6\std{1.1} & 81.6\std{1.2} & 48.8\std{2.7} \\
75\% (479/402/432) & 81.2\std{1.4} & 59.6\std{2.1} & 92.5\std{2.3} & 84.8\std{0.9} & 52.1\std{2.5} \\
100\% (638/537/578) & 83.7\std{0.6} & 64.9\std{1.0} & 93.4\std{1.0} & 86.1\std{1.5} & 58.5\std{1.1} \\
\bottomrule
\end{tabular}
}
\caption{\textbf{Crown-view BSM student on a per-species fraction of the training crowns} (training crowns per group in brackets), BCI test split ($N=756$; 260/217/279 test crowns in Head/Medium/Tail), mean$\pm$std over 5 seeds. The 100\% row is the BSM baseline of Table~\ref{tab:lt_baselines_full}.}
\label{tab:data_curve}
\end{table}

\lockc{figure}{6}

\newpage

\lockc{section}{5}\section{Training and Evaluation Recipe Details}
\label{app:recipe_details}

\paragraph{Tile extraction, augmentation, and sampling.}
Every training crown is visited once per epoch in shuffled order and contributes eight tiles, each drawn independently, with replacement, from the tiles of its sliding-window grid ($336\,\text{px}$, overlap $0.50$) whose mask coverage is at least $0.30$. Crowns with no such tile are excluded from training ($3$ out of $1{,}757$ crown-view images and $1$ out of $1{,}757$ close-ups on BCI; $44$ out of $2{,}466$ on TBS). Each drawn tile is then augmented independently with a random D4 transform ($90^\circ$ rotations and flips). The crown order is uniform over crowns, so species balancing is left to the loss, except for the resampling baselines of Table~\ref{tab:lt_baselines_full}. At test time, nothing is sampled: every crown is evaluated on all tiles of its sliding-window grid ($336\,\text{px}$, overlap $0.50$), with no coverage filter and no pixel mask, since no mask exists at deployment, so every test crown is scored; the per-tile softmax outputs are averaged into one crown prediction (Appendix~\ref{sec:bench_aggregation}). The coverage, overlap and context choices are ablated in Appendix~\ref{sec:bench_mask_filtering}, and the optimization schedule is in Appendix~\ref{supp:hparams}.
\lockc{section}{6}\section{Implementation Details}
\label{sec:supp_implementation}

\lockc{subsection}{1}\subsection{Batch Setups}
\label{supp:batches}

The eight tiles of a crown are placed consecutively in a batch so that they share one image decode. A training epoch is about $1{,}757\times8\approx14{,}000$ tiles, about $220$ optimization steps at batch size $64$. Each batch holds eight tiles from each of eight crowns; tiles of one crown share metadata, background and illumination, so a batch of $64$ tiles carries at most eight independent samples.


\lockc{subsection}{2}\subsection{Training Schedules and Optimization Setup}
\label{supp:hparams}

\paragraph{Common optimization settings.}
All fine-tuning experiments optimize parameters using AdamW with bfloat16 mixed precision. Models are trained for 100 epochs with a batch size of 64 tiles (eight tiles from each of the eight crowns), using a cosine annealing learning rate schedule with a 5-epoch linear warmup from $2\times10^{-8}$ to the peak classification head learning rate ($\eta$), decaying to a floor of $2\times10^{-7}$. Gradient norms are clipped at 1.0, and classifier head dropout is set to zero. For full fine-tuning, the backbone learning rate is $0.5\times\eta$. Checkpoints are selected based on the highest validation macro-F1 achieved from epoch 5 onward. Linear probing experiments freeze the backbone encoder and train a linear head for 50 epochs without warmup.

\paragraph{Modality-specific fine-tuning.}
\begin{itemize}[noitemsep,topsep=2pt]
    \item \textbf{Crown-view fine-tuning:} Fine-tuning parameters for ViTs (DINOv3, DINOv2, PlantCLEF) recipe of \citep{endres2026estimating}\ ($\eta = 5\times 10^{-5}$, weight decay $\lambda = 0$). SwinV2, ConvNeXtV2, ResNet50, and BioCLIP models adopt learning rates aligned with their default domain specifications. 
    \item \textbf{Close-up fine-tuning (teacher models):} Close-up teacher networks are trained using D4 augmentation, a head learning rate of $\eta = 6\times 10^{-5}$, and weight decay of $\lambda = 2\times 10^{-5}$. These were found by a Bayesian search over learning rate in $[5\times10^{-6},8\times10^{-5}]$, weight decay in $[10^{-6},3\times10^{-4}]$ and classifier dropout in $\{0,0.1,0.2\}$ at batch size $32$, then rescaled to batch size $64$.
\end{itemize}

\lockc{subsection}{3}\subsection{Backbone Selection: Probing vs. Fine-Tuning}
\label{sec:backbone_eval}

We benchmark 15 backbones at Small, Base and Large scale under linear probing (LP, a linear head on a frozen backbone) and fine-tuning (FT, all parameters updated) (Table~\ref{tab:backbone-prescreen}); all numbers are the mean $\pm$ sample standard deviation over 5 seeds on the BCI test set ($N=756$ crowns, 65 species), with no pixel mask and mean-softmax pooling. Fine-tuning beats linear probing everywhere and close-ups beat crown-view images throughout. Among Base models, \textbf{DINOv3 ViT-B/16} has the best linear probing on both views ($46.2$ crown-view / $66.2$ close-up macro-F1) and fine-tunes to $56.7$ / $70.3$ at $224\,\text{px}$, below some other Base models. \textbf{Decision.} DINOv3 ViT-B/16 for both student and teacher, as the anchor of all distillation experiments; linear probing is the deployment-friendly setting. The Large model fine-tunes higher ($61.1$ vs.\ $56.7$ crown-view, $72.6$ vs.\ $70.3$ close-up) but costs with a higher computational cost.

\lockc{table}{14}\begin{table*}[t]
\centering
\scriptsize
\setlength{\tabcolsep}{3.2pt}
\caption{\textbf{Backbone comparison across model families.} Linear probing (LP) vs. fine-tuning (FT) of 15 backbones; bold is the best per column within each size category. Params is the backbone's parameter count in millions (encoder only, without classification head). $^*$Evaluated at $224\,\text{px}$ to keep it comparable, which is not their native resolution. $^\dagger$PlantNet PN-22M checkpoint. SwinV2 models keep the resolution of their released checkpoints ($256\,\text{px}$ for Small and Base, $384\,\text{px}$ for Large), so their resolution differs from the other backbones. $\star$ marks the adopted backbone (DINOv3 ViT-B/16, the anchor of all distillation experiments).}
\label{tab:backbone-prescreen}
\vspace{1.5mm}
\ShrinkToFit{%
\begin{tabular}{@{}lrlrrrrrrrr@{}}
\toprule
& & & \multicolumn{4}{c}{\textbf{Crown View}} & \multicolumn{4}{c}{\textbf{Close-up}} \\
\cmidrule(lr){4-7}\cmidrule(lr){8-11}
& & & \multicolumn{2}{c}{Linear Probing} & \multicolumn{2}{c}{Fine-Tuned} & \multicolumn{2}{c}{Linear Probing} & \multicolumn{2}{c}{Fine-Tuned} \\
Backbone & Params (M) & Res. & Top-1 & Macro-F1 & Top-1 & Macro-F1 & Top-1 & Macro-F1 & Top-1 & Macro-F1 \\
\midrule
\multicolumn{11}{@{}l}{\textit{Small Scale}} \\
\midrule
DINOv3 ViT-S/16~\citep{simeoni2025dinov3} & 22 & 224px &\textbf{69.5}\std{0.6}&\textbf{41.1}\std{0.8}&\textbf{78.4}\std{0.7}& 50.4\std{1.5} &\textbf{81.6}\std{0.2}&\textbf{57.0}\std{0.7}&\textbf{85.6}\std{0.6}& 63.7\std{1.5}  \\
SwinV2-Small~\citep{liu2022swin} & 49 & 256px & 38.7\std{0.7} & 11.9\std{0.9} & 77.8\std{0.7} &\textbf{51.1}\std{1.9}& 50.5\std{0.8} & 19.1\std{0.8} & 85.4\std{0.5} &\textbf{64.6}\std{1.4} \\
PE-Core-Small~\citep{bolya2026perception} & 22 & 224px\textsuperscript{*} & 22.3\std{1.3} & 9.3\std{0.5} & 48.5\std{8.1} & 21.7\std{5.0} & 36.2\std{3.1} & 17.0\std{2.1} & 60.9\std{2.1} & 38.4\std{1.4}  \\
\midrule
\multicolumn{11}{@{}l}{\textit{Base Scale}} \\
\midrule
DINOv3 ViT-B/16 $\star$~\citep{simeoni2025dinov3} & 86 & 224px &\textbf{73.1}\std{0.8}&\textbf{46.2}\std{1.6}& 80.7\std{1.0} & 56.7\std{5.2} &\textbf{85.3}\std{0.6}&\textbf{66.2}\std{1.0}&\textbf{87.7}\std{0.4}&\textbf{70.3}\std{0.6} \\
ConvNeXtV2-Base~\citep{woo2023convnext} & 88 & 224px\textsuperscript{*} & 67.4\std{0.3} & 36.5\std{0.7} & 79.6\std{1.6} & 55.1\std{3.2} & 78.9\std{0.3} & 50.7\std{0.4} & 86.5\std{0.7} & 67.9\std{1.5}  \\
PlantCLEF ViT-B/14~\citep{goeau2025overview} & 87 & 224px\textsuperscript{*} & 64.5\std{0.5} & 31.1\std{0.7} & 81.2\std{0.8} & 57.3\std{3.4} & 79.0\std{0.1} & 48.3\std{0.4} & 87.7\std{0.6} & 70.3\std{1.5}  \\
SimDINOv2 ViT-B/16~\citep{moummad2026self} & 86 & 224px & 59.8\std{0.8} & 27.1\std{1.0} & 80.2\std{0.4} & 56.1\std{0.9} & 76.9\std{0.3} & 45.1\std{0.5} & 85.3\std{0.6} & 65.2\std{1.8}  \\
PE-Core-Base~\citep{bolya2026perception} & 86 & 224px & 50.6\std{2.1} & 26.7\std{1.6} & 56.7\std{3.7} & 30.4\std{1.6} & 75.1\std{1.4} & 48.5\std{2.3} & 75.3\std{1.3} & 50.5\std{1.3}  \\
BioCLIP v1~\citep{stevens2024bioclip} & 86 & 224px & 52.7\std{0.4} & 22.5\std{0.6} & 71.4\std{1.7} & 40.7\std{1.2} & 65.3\std{1.1} & 32.4\std{0.8} & 79.5\std{0.6} & 47.9\std{1.1}  \\
ResNet50~\citep{he2016deep} & 24 & 224px\textsuperscript{*} & 42.6\std{0.3} & 14.0\std{0.3} & 77.1\std{1.4} & 50.4\std{3.5} & 43.0\std{0.4} & 13.3\std{0.5} & 86.6\std{0.6} & 68.9\std{1.0}  \\
SwinV2-Base~\citep{liu2022swin} & 87 & 256px & 42.7\std{1.1} & 13.3\std{0.6} &\textbf{81.9}\std{0.4}&\textbf{58.3}\std{0.7}& 60.0\std{0.7} & 25.2\std{0.5} & 87.2\std{0.2} & 69.1\std{1.2}  \\
\midrule
\multicolumn{11}{@{}l}{\textit{Large Scale}} \\
\midrule
DINOv3 ViT-L/16~\citep{simeoni2025dinov3} & 303 & 224px &\textbf{73.8}\std{1.5}&\textbf{46.3}\std{1.6}&\textbf{82.9}\std{0.8}&\textbf{61.1}\std{1.4}& 87.0\std{0.8} & 70.4\std{2.2} & 88.0\std{0.5} & 72.6\std{1.1}  \\
ConvNeXtV2-Large~\citep{woo2023convnext} & 196 & 224px\textsuperscript{*} & 70.2\std{0.4} & 39.7\std{1.1} & 79.1\std{1.0} & 54.9\std{2.0} & 81.4\std{0.5} & 56.4\std{1.7} & 86.0\std{0.5} & 66.1\std{1.8}  \\
BioCLIP v2.5~\citep{gu2026bioclip} & 632 & 224px & 68.5\std{0.7} & 39.2\std{0.4} & 75.9\std{0.6} & 45.6\std{2.0} & 82.4\std{0.4} & 57.0\std{0.6} & 80.6\std{1.3} & 53.1\std{1.3}  \\
DINOv3 ViT-L/16 (SAT)~\citep{simeoni2025dinov3} & 303 & 224px & 67.0\std{0.9} & 37.2\std{0.6} & 79.0\std{0.6} & 52.2\std{2.8} & 67.1\std{1.5} & 38.8\std{0.7} & 84.9\std{0.6} & 64.4\std{1.7}  \\
DINOv2 ViT-L/14~\citep{oquab2023dinov2} & 304 & 224px\textsuperscript{*} & 67.2\std{0.8} & 36.3\std{0.9} & 81.1\std{0.5} & 60.0\std{1.1} & 83.8\std{0.2} & 61.6\std{0.3} & 86.7\std{1.0} & 68.3\std{1.9}  \\
SimDINOv2 ViT-L/16~\citep{moummad2026self} & 303 & 224px & 65.6\std{0.6} & 34.7\std{1.4} & 80.1\std{0.3} & 55.9\std{0.8} & 78.7\std{0.8} & 48.7\std{1.2} & 85.6\std{1.2} & 65.2\std{1.8}  \\
SimDINOv2 ViT-L/16 (PN-22M)\textsuperscript{\dag}~\citep{moummad2026self} & 303 & 224px & 67.6\std{0.7} & 38.3\std{1.2} & 71.6\std{5.4} & 47.1\std{4.3} &\textbf{87.1}\std{0.4}&\textbf{71.4}\std{1.5}& 86.6\std{0.5} & 69.9\std{1.4}  \\
BioCLIP v2~\citep{gu2026bioclip} & 304 & 224px & 60.0\std{0.7} & 32.0\std{1.0} & 74.4\std{1.3} & 43.4\std{2.0} & 79.9\std{0.5} & 52.4\std{1.0} & 80.7\std{0.5} & 49.2\std{1.4}  \\
SwinV2-Large~\citep{liu2022swin} & 195 & 384px & 53.4\std{1.1} & 20.9\std{0.6} & 81.9\std{1.0} & 58.2\std{2.4} & 75.7\std{0.4} & 40.3\std{0.7} &\textbf{88.6}\std{0.3}&\textbf{73.5}\std{1.0} \\
PE-Core-Large~\citep{bolya2026perception} & 304 & 224px\textsuperscript{*} & 45.0\std{0.7} & 14.9\std{0.8} & 78.5\std{1.5} & 54.0\std{1.3} & 65.5\std{1.3} & 30.6\std{1.1} & 87.1\std{0.4} & 69.5\std{1.2}  \\
\bottomrule
\end{tabular}%
}
\end{table*}

\lockc{subsection}{4}\subsection{Unified Backbone Panel and Pretraining Data}
\label{supp:backbone_table}

Table~\ref{tab:hparams} lists the pretraining data, the fine-tuning hyperparameters for each modality and the probing protocol of every backbone. All checkpoints are public releases used as published, without additional domain pretraining.

\lockc{table}{15}\begin{table*}[t]
\centering
\caption{\textbf{Summary of model backbone specifications, pretraining, fine-tuning setups (listed separately for Crown-view and Close-up modalities), and linear probing settings.} $\eta$ is the head learning rate and $\lambda$ the weight decay; the schedule is the one in Appendix~\ref{supp:hparams}.}
\label{tab:hparams}
\vspace{0.4em}
\setlength{\tabcolsep}{4pt}
\resizebox{\linewidth}{!}{%
\begin{tabular}{@{}lllcc l@{}}
\toprule
& & & \multicolumn{2}{c}{\textbf{Fine-Tuning Setup ($\eta, \lambda$)}} & \\
\cmidrule(lr){4-5}
\textbf{Backbone Architecture} & \textbf{Model Size} & \textbf{Pretraining Data} & \textbf{Crown-view} & \textbf{Close-up} & \textbf{Linear Probing ($\eta$, Epochs)} \\
\midrule
DINOv3~\citep{simeoni2025dinov3} & ViT-S, B, L/16 & LVD-1689M & $5\times10^{-5},\; 0$ & $6\times10^{-5},\; 2\times10^{-5}$ & $\eta = 10^{-3}$ (50 ep) \\
DINOv3 (SAT)~\citep{simeoni2025dinov3} & ViT-L/16 & SAT-493M (satellite) & $5\times10^{-5},\; 0$ & $6\times10^{-5},\; 2\times10^{-5}$ & $\eta = 10^{-3}$ (50 ep) \\
DINOv2~\citep{oquab2023dinov2} & ViT-L/14 & LVD-142M & $5\times10^{-5},\; 0$ & $5\times10^{-5},\; 0$ & $\eta = 5\times10^{-5}$ (50 ep) \\
PlantCLEF~\citep{goeau2025overview} & ViT-B/14 & LVD-142M $\to$ PlantCLEF-2024 & $5\times10^{-5},\; 0$ & $5\times10^{-5},\; 0$ & $\eta = 5\times10^{-5}$ (50 ep) \\
SimDINOv2~\citep{moummad2026self} & ViT-B/16, L/16 & SSLPlant (Botanical) & $2.5\times10^{-5},\; 0$ & $2.5\times10^{-5},\; 0$ & $\eta = 2.5\times10^{-5}$ (50 ep) \\
SimDINOv2 (PN-22M)~\citep{moummad2026self} & ViT-L/16 & PlantNet-22M + ImageNet-1k & $2.5\times10^{-5},\; 0$ & $2.5\times10^{-5},\; 0$ & $\eta = 2.5\times10^{-5}$ (50 ep) \\
SwinV2~\citep{liu2022swin} & Small, Base, Large & ImageNet-1k (S); 22k$\to$1k (B, L) & $10^{-5},\; 0$ & $10^{-5},\; 0$ & $\eta = 10^{-5}$ (50 ep) \\
ConvNeXtV2~\citep{woo2023convnext} & Base, Large & ImageNet-1k (FCMAE) $\to$ 22k$\to$1k & $1.4\times10^{-4},\; 10^{-4}$ & $1.4\times10^{-4},\; 10^{-4}$ & $\eta = 1.4\times10^{-4}$ (50 ep) \\
ResNet50~\citep{he2016deep} & R-50 & ImageNet-1k & $1.4\times10^{-4},\; 10^{-4}$ & $1.4\times10^{-4},\; 10^{-4}$ & $\eta = 1.4\times10^{-4}$ (50 ep) \\
PE-Core~\citep{bolya2026perception} & Small, Base, Large & Meta image--text pairs & $10^{-5},\; 2\times10^{-4}$ & $10^{-5},\; 2\times10^{-4}$ & $\eta = 10^{-3}$ ($10^{-5}$ for L, 50 ep) \\
BioCLIP v1~\citep{stevens2024bioclip} & ViT-B/16 & TreeOfLife-10M & $5\times10^{-5},\; 5\times10^{-5}$ & $5\times10^{-5},\; 5\times10^{-5}$ & $\eta = 10^{-4}\!\to\!10^{-6}$ (30 ep) \\
BioCLIP v2~\citep{gu2026bioclip} & ViT-B/16 & TreeOfLife-200M & $5\times10^{-5},\; 5\times10^{-5}$ & $5\times10^{-5},\; 5\times10^{-5}$ & $\eta = 10^{-4}\!\to\!10^{-6}$ (30 ep) \\
BioCLIP v2.5~\citep{gu2026bioclip} & ViT-H/14 & TreeOfLife-200M & $2.5\times10^{-5},\; 5\times10^{-5}$ & $2.5\times10^{-5},\; 5\times10^{-5}$ & $\eta = 10^{-4}\!\to\!10^{-6}$ (30 ep) \\
\bottomrule
\end{tabular}%
}
\end{table*}

\lockc{subsection}{5}\subsection{Benchmark Hyperparameters}
\label{supp:bench_hparams}

Table~\ref{tab:bench_hparams} lists the values searched for each method of Table~\ref{tab:benchmark}; the Vanilla KD grid follows \citep{hinton2015distilling}. Tuning uses labeled crowns only (no unlabeled set), the BSM student and the fixed BSM close-up teacher, on BCI; Vanilla KD was also searched on TBS, and the TBS runs reuse the setups of the best methods on BCI. Each configuration is run on one seed
and ranked by the crown-level validation macro-F1 of the best-validation checkpoint, computed with the same evaluation setup as on the test
(mean-softmax over tiles, with no post-hoc adjustment); test crowns are never read during selection. The best method is run over five seeds. 

\lockc{table}{16}\begin{table*}[t]
\centering\small
\setlength{\tabcolsep}{4pt}
\caption{\textbf{Hyperparameters searched per method; the best method is in bold.} The balanced softmax cross-entropy term has weight one; $\lambda_L$ is the weight of the distillation term on the labeled crowns, $\lambda_U$ that of the distillation term on the unlabeled set, and $T$ is the temperature.}
\label{tab:bench_hparams}
\vspace{0.4em}
\ShrinkToFit{%
\begin{tabular}{@{}ll@{}}
\toprule
\textbf{Method} & \textbf{Values tried} \\
\midrule
Vanilla KD (donor) & $\lambda_L \in \{0, 0.11, 0.25, 0.43, 0.67, 1, \mathbf{1.5}, 2.33, 4, 9\}$, $T = 1, \mathbf{2}, 4$  \\
Unlabeled-set methods & $\lambda_L$, $T$ from Vanilla KD; $\lambda_U = 1$ (fixed) \\
\midrule
BKD & $\lambda_L \in \{0.43, \mathbf{1}, 2.33\}$, $T \in \{\mathbf{2}, 4\}$ \\
DKD & $\beta \in \{\mathbf{2}, 4, 8\}$, $T \in \{\mathbf{2}, 4\}$ \\
TCKD ($\beta = 0$) & $T \in \{\mathbf{2}, 4\}$ \\
LTKD & cross $\in \{2, \mathbf{6}, 10\}$, within $\in \{\mathbf{1}, 6\}$ \\
CRD & weight $\in \{\mathbf{0.8}, 2, 8\}$, $T \in \{\mathbf{0.07}, 0.2\}$ \\
\midrule
FitNets & $\lambda \in \{\mathbf{0.1}, 1, 10\}$, layer $\in \{\mathbf{6}, 9\}$ \\
ReviewKD & $\lambda \in \{\mathbf{0.5}, 1, 2, 4, 8, 16\}$ \\
RKD & scale $\in \{0.1, 1, \mathbf{10}\}$, layer $\in \{9, \mathbf{12}\}$ \\
CORAL & weight $\in \{1, 10, \mathbf{100}\}$, layer $\in \{\mathbf{9}, 12\}$ \\
SPKD & $\lambda \in \{10, \mathbf{30}, 100, 300, 1000, 3000\}$ \\
\midrule
DIST, ZScoreKD, LDRLD, SKD & fixed defaults, no sweep \\
\bottomrule
\end{tabular}%
}
\end{table*}

\textbf{Average rank (Tables~\ref{tab:lt_baselines_full} and~\ref{tab:benchmark}).} For each row, the mean of its ranks over the ten metric columns (five metrics at each of two sites or views), taken among the student rows only (the close-up teacher is excluded). Rank 1 is best, so lower is better; ties share the mean of the ranks they span.

\lockc{subsection}{6}\subsection{Compute Infrastructure}
\label{supp:compute}

Experiments were conducted using single NVIDIA H100 GPUs (80\,GB VRAM) on a compute cluster. Model implementations rely on PyTorch 2.9.1, \texttt{timm} 1.0.24, and PyTorch Lightning 2.6.0. 



\newpage
\lockc{section}{7}\section{Recipe Ablations}
\label{app:recipe_ablations}

Each sweep varies one design axis of the fixed recipe and inherits the best method of the sweeps before it.

Table~\ref{tab:recipe_ablations} reports test macro-F1 as the mean $\pm$ sample standard deviation over 5 seeds on the BCI test set ($N=756$ crowns, 65 species), with no pixel mask and mean-softmax pooling. Linear probing (LP) trains a linear head on a frozen backbone; fine-tuning (FT) updates all parameters. Two settings are tied if their macro-F1 differs by less than seed noise, and when they disagree we favor the deployment constraints. Bold is the best value per column within a block and $\star$ marks the adopted setting, which a \textbf{Decision} line states. 

\lockc{table}{17}\begin{table*}[t]
\centering
\scriptsize
\setlength{\tabcolsep}{3.5pt}
\caption{\textbf{Recipe ablations.} Test macro-F1 (\%) on BCI (mean$\,\pm\,$std over 5 seeds), linear probing (LP) and fine-tuning (FT), with no pixel mask and mean-softmax pooling except in the oracle block. Each block varies one axis and inherits the best methods of the blocks above it; $\star$ is the adopted setting and bold the best value per column within a block. The layer block probes intermediate transformer blocks, so it has no FT cells. The last block, the test-time mask oracle, filters test tiles by the ground-truth mask: it is a reference upper bound, not a recipe choice, and only its mask-free row ($\star$, the adopted evaluation) is a result (close-up FT cells use the D4-only checkpoint of the augmentation-strength block).}
\label{tab:recipe_ablations}
\vspace{1.5mm}
\begin{minipage}[t]{0.49\textwidth}
\centering
\ShrinkToFit{%
\begin{tabular}{@{}lrrrr@{}}
\toprule
& \multicolumn{2}{c}{\textbf{Crown-view}} & \multicolumn{2}{c}{\textbf{Close-up}} \\
\cmidrule(lr){2-3}\cmidrule(lr){4-5}
Setting & LP & FT & LP & FT \\
\midrule
\multicolumn{5}{@{}l}{\textit{Data-augmentation placement} (SW 336\,px)} \\
None & 44.3\std{1.6} & 57.1\std{2.8} & \textbf{71.4}\std{0.2} & 72.0\std{2.5} \\
After tiling $\star$ & \textbf{45.4}\std{0.8} & 58.6\std{1.3} & 70.1\std{1.3} & \textbf{72.6}\std{0.7} \\
Before tiling & 45.2\std{2.6} & \textbf{58.8}\std{2.4} & 69.8\std{1.9} & 72.0\std{1.1} \\
\midrule
\multicolumn{5}{@{}l}{\textit{Framework} (SW = sliding window, RRC = random resized crop)} \\
SW, 224\,px & \textbf{46.2}\std{1.6} & 56.7\std{5.2} & 66.1\std{1.4} & 70.3\std{0.6} \\
SW, 336\,px $\star$ & 45.4\std{0.8} & \textbf{58.6}\std{1.3} & 70.1\std{1.3} & 72.6\std{0.7} \\
SW, 448\,px & 43.7\std{0.8} & 56.5\std{1.5} & \textbf{70.5}\std{1.0} & 74.1\std{0.8} \\
SW, 512\,px & 38.4\std{0.9} & 56.1\std{0.7} & 70.1\std{1.6} & \textbf{74.3}\std{1.0} \\
RRC, 224\,px & 25.0\std{0.8} & 49.0\std{0.9} & 49.7\std{1.3} & 53.8\std{2.3} \\
RRC, 336\,px & 30.6\std{0.3} & 53.5\std{2.6} & 56.5\std{1.3} & 59.5\std{1.0} \\
RRC, 448\,px & 32.9\std{0.8} & 55.4\std{1.4} & 58.8\std{1.2} & 62.9\std{0.6} \\
RRC, 512\,px & 33.8\std{1.1} & 54.9\std{2.2} & 59.6\std{0.3} & 66.4\std{1.2} \\
\midrule
\multicolumn{5}{@{}l}{\textit{Augmentation strength} (SW 336\,px, after tiling)} \\
D4 only $\star$ & \textbf{45.7}\std{1.0} & 58.6\std{1.3} & 70.1\std{1.3} & \textbf{73.3}\std{1.3} \\
+ vflip & 45.0\std{0.6} & 59.6\std{1.5} & 70.2\std{1.6} & 72.9\std{1.1} \\
+ vflip + affine & 45.3\std{1.5} & \textbf{60.1}\std{1.4} & 71.7\std{0.7} & 72.8\std{1.2} \\
+ vflip + posterize & 45.6\std{0.5} & 57.6\std{1.8} & 71.1\std{0.7} & 72.6\std{0.7} \\
+ vflip + affine + posterize & 45.2\std{2.3} & 59.6\std{2.1} & \textbf{71.8}\std{0.9} & 73.1\std{1.3} \\
\midrule
\multicolumn{5}{@{}l}{\textit{Test-time pooling} (SW 336\,px, D4 only)} \\
Mean softmax $\star$ & \textbf{45.4}\std{0.8} & \textbf{58.6}\std{1.3} & 70.1\std{1.3} & 73.3\std{1.3} \\
Mean embedding & 44.6\std{0.4} & 58.5\std{0.7} & 64.8\std{1.2} & 72.4\std{1.1} \\
Confidence-weighted avg. & 45.0\std{0.8} & 58.5\std{1.1} & \textbf{70.2}\std{1.2} & \textbf{73.3}\std{1.6} \\
Single center tile & 37.3\std{0.3} & 53.9\std{2.0} & 53.4\std{1.1} & 58.9\std{1.3} \\
Max softmax & 40.5\std{0.3} & 50.7\std{0.6} & 69.4\std{1.3} & 64.4\std{1.8} \\
\midrule
\multicolumn{5}{@{}l}{\textit{Tiles per crown per epoch} (SW 336\,px, after tiling)} \\
1 & 37.0\std{2.3} & 55.9\std{1.3} & 64.9\std{0.8} & 68.4\std{1.8} \\
2 & 41.3\std{1.0} & 58.0\std{1.1} & 66.1\std{2.1} & 71.3\std{1.2} \\
4 & 43.7\std{1.5} & 57.9\std{3.1} & 68.7\std{1.8} & 71.0\std{1.3} \\
8 $\star$ & \textbf{45.7}\std{1.0} & 58.6\std{1.3} & 70.1\std{1.3} & \textbf{73.3}\std{1.3} \\
16 & 43.4\std{0.6} & 59.3\std{3.5} & 70.0\std{1.5} & 73.2\std{1.8} \\
32 & 44.8\std{1.9} & \textbf{59.5}\std{1.1} & \textbf{71.6}\std{0.7} & 72.1\std{3.3} \\
\bottomrule
\end{tabular}%
}
\end{minipage}\hfill
\begin{minipage}[t]{0.49\textwidth}
\centering
\ShrinkToFit{%
\begin{tabular}{@{}lrrrr@{}}
\toprule
& \multicolumn{2}{c}{\textbf{Crown-view}} & \multicolumn{2}{c}{\textbf{Close-up}} \\
\cmidrule(lr){2-3}\cmidrule(lr){4-5}
Setting & LP & FT & LP & FT \\
\midrule
\multicolumn{5}{@{}l}{\textit{Training mask-coverage threshold} (SW 336\,px, overlap 0.50)} \\
0.10 & 45.0\std{0.6} & 57.9\std{1.6} & 68.0\std{2.3} & 71.9\std{1.2} \\
0.30 $\star$ & \textbf{45.7}\std{1.0} & \textbf{59.1}\std{2.0} & 70.1\std{1.3} & 73.3\std{1.3} \\
0.50 & 45.2\std{1.4} & 56.4\std{3.3} & \textbf{70.3}\std{0.6} & \textbf{73.7}\std{1.3} \\
0.70 & 42.0\std{1.2} & 56.8\std{1.5} & 66.5\std{2.8} & 72.8\std{1.9} \\
0.90 & 38.7\std{0.9} & 47.6\std{2.4} & 68.2\std{1.4} & 73.1\std{1.3} \\
1.00 & 32.5\std{0.6} & 41.4\std{1.6} & 68.7\std{0.9} & 71.1\std{2.1} \\
\midrule
\multicolumn{5}{@{}l}{\textit{Tile overlap} (SW 336\,px, coverage 0.30)} \\
0.00 & 44.2\std{1.0} & 57.9\std{2.7} & 68.7\std{1.8} & 73.5\std{1.2} \\
0.25 & 42.1\std{2.8} & 58.5\std{2.2} & 69.7\std{1.7} & 73.1\std{1.6} \\
0.50 $\star$ & \textbf{45.7}\std{1.0} & \textbf{59.1}\std{2.0} & \textbf{70.1}\std{1.3} & 73.3\std{1.3} \\
0.75 & 44.5\std{1.5} & 58.9\std{1.3} & 70.0\std{2.3} & \textbf{73.6}\std{2.4} \\
\midrule
\multicolumn{5}{@{}l}{\textit{Background context} (SW 336\,px, coverage 0.30, overlap 0.50)} \\
With context $\star$ & \textbf{45.7}\std{1.0} & \textbf{59.1}\std{2.0} & \textbf{70.1}\std{1.3} & \textbf{73.3}\std{1.3} \\
Masked to channel mean & 39.7\std{1.1} & 53.8\std{1.6} & 69.8\std{1.8} & 72.9\std{1.8} \\
\midrule
\multicolumn{5}{@{}l}{\textit{Probed layer} (\texttt{[CLS]}, LP only)} \\
L4 & 16.6\std{1.0} & -- & 7.5\std{0.2} & -- \\
L6 & 26.7\std{0.9} & -- & 24.4\std{0.1} & -- \\
L8 & 32.4\std{0.7} & -- & 31.5\std{1.0} & -- \\
L10 & 31.8\std{1.8} & -- & 42.7\std{0.2} & -- \\
L12 $\star$ & \textbf{45.4}\std{0.8} & -- & \textbf{70.1}\std{1.3} & -- \\
\midrule
\multicolumn{5}{@{}l}{\textit{Test-time mask oracle} (reference upper bound, not a recipe choice)} \\
0.00 (mask-free) $\star$ & 45.4\std{0.8} & 58.6\std{1.3} & 70.1\std{1.3} & 73.3\std{1.3} \\
0.15 & 45.6\std{0.7} & 58.6\std{1.3} & 74.9\std{1.4} & 78.1\std{1.6} \\
0.30 & 46.4\std{1.0} & 58.7\std{1.3} & 75.2\std{1.4} & \textbf{78.3}\std{1.5} \\
0.50 & 47.2\std{1.7} & \textbf{58.9}\std{1.6} & 75.1\std{1.3} & 78.2\std{1.4} \\
0.70 & 46.8\std{1.1} & 58.3\std{1.3} & 75.3\std{1.4} & 78.1\std{1.6} \\
0.90 & \textbf{47.5}\std{0.5} & 58.0\std{1.5} & \textbf{75.6}\std{1.7} & 78.2\std{1.5} \\
1.00 & 47.4\std{1.0} & 57.0\std{1.1} & 75.1\std{1.4} & 77.8\std{1.3} \\
\bottomrule
\end{tabular}%
}
\end{minipage}
\end{table*}


\lockc{subsection}{1}\subsection{Placement of Data Augmentation}
\label{sec:bench_augmentation}

The \emph{Data-augmentation placement} block of Table~\ref{tab:recipe_ablations} (SW $336\,\text{px}$) compares D4 augmentation (four $90^\circ$ rotations and flips) applied before tiling, after tiling on each patch, or omitted. After tiling is best or tied in macro-F1 everywhere except close-up linear probing, where omitting it is higher ($71.4$ vs.\ $70.1$); for the fine-tuned crown-view, before and after tiling are tied ($58.8$ vs.\ $58.6$). \textbf{Decision.} We augment after tiling, since it is best or tied for the crown-view student and the fine-tuned close-up teacher.

\lockc{subsection}{2}\subsection{Tile Scale and Framework}
\label{sec:bench_tilescale}

The \emph{Framework} block of Table~\ref{tab:recipe_ablations} compares sliding-window (SW) grids and random resized crops (RRC) at $\{224,336,448,512\}\,\text{px}$. SW beats RRC at every scale and for both views. \textbf{Decision.} $336\,\text{px}$ for both views: it is best for the fine-tuned crown-view student ($58.6$ vs.\ $56.5$ at $448\,\text{px}$), and we keep one recipe across the whole method family. Fine-tuned close-ups gain $1.5$--$1.7$ macro-F1 at $448$--$512\,\text{px}$, but with linear probing the close-up difference is within seed noise ($70.5$ at $448\,\text{px}$ vs.\ $70.1$).

\lockc{subsection}{3}\subsection{Augmentation Strength}
\label{sec:bench_aug_strength}

The \emph{Augmentation strength} block of Table~\ref{tab:recipe_ablations} (SW $336\,\text{px}$, after tiling) starts from plain D4 and adds vertical flips, affine jitter and 4-bit posterization that have been proven helpful in this domain \citep{moummad2026self, endres2026estimating}. \textbf{Decision.} Plain D4. Heavier augmentation raises fine-tuned crown-view macro-F1 by up to $1.5$ ($60.1$ with vertical flips and affine jitter), within seed noise, and does not help the close-up teacher; we keep the simplest augmentation, shared by both views.

\lockc{subsection}{4}\subsection{Multi-Tile Pooling and Aggregation}
\label{sec:bench_aggregation}

The \emph{Test-time pooling} block of Table~\ref{tab:recipe_ablations} (SW $336\,\text{px}$, D4 only) compares mean softmax, confidence-weighted averaging, mean embedding, max-softmax pooling and a single center tile for turning tile predictions into a crown prediction; a single center tile loses up to $14.4$ macro-F1 on fine-tuned close-ups. \textbf{Decision.} Mean of per-tile softmax. It is tied with confidence-weighted averaging (fine-tuned crown-view $58.6$ vs.\ $58.5$) and has no extra parameter, while max pooling and single tile setups are clearly worse.

\lockc{subsection}{5}\subsection{Tile Sampling Density During Training}
\label{sec:bench_tile_sampling}

The \emph{Tiles per crown per epoch} block of Table~\ref{tab:recipe_ablations} (SW $336\,\text{px}$, after tiling) varies the tiles sampled per crown per epoch over $\{1,2,4,8,16,32\}$; fewer than $4$ clearly lower macro-F1, most sharply under linear probing, and gains saturate at $8$. \textbf{Decision.} $8$ tiles per crown per epoch: more tiles are within seed noise (fine-tuned crown-view $59.5$ at $32$ vs.\ $58.6$), while training time grows with the number of tiles.

\lockc{subsection}{6}\subsection{Mask-Coverage Filtering, Overlap, and Context}
\label{sec:bench_mask_filtering}

\paragraph{Coverage.} The \emph{Training mask-coverage threshold} block of Table~\ref{tab:recipe_ablations} (SW $336\,\text{px}$, overlap $0.50$) sweeps the minimum tile coverage from $0.10$ to $1.00$; thresholds above $0.70$ exclude small crowns and lose rare species (Table~\ref{tab:maskcoverage-classdrop}). \textbf{Decision.} Coverage $0.30$: best for the fine-tuned crown-view ($59.1$ vs.\ $56.4$ at $0.50$) and tied with $0.50$ for the close-up model.

\paragraph{Overlap.} The \emph{Tile overlap} block of Table~\ref{tab:recipe_ablations} (SW $336\,\text{px}$, coverage $0.30$) sweeps the tile overlap from $0.00$ to $0.75$. \textbf{Decision.} Overlap $0.50$: best for the fine-tuned crown-view and tied with $0.75$, which costs more compute.

\paragraph{Background context.} The \emph{Background context} block of Table~\ref{tab:recipe_ablations} (SW $336\,\text{px}$, coverage $0.30$, overlap $0.50$) compares keeping the natural canopy around the crown with setting non-crown pixels to the channel mean; context improves crown-view fine-tuning ($59.1$ vs.\ $53.8$ macro-F1). \textbf{Decision.} We retain the background; masks only guide tile selection.

\paragraph{Test-time mask oracle.} The \emph{Test-time mask oracle} block of Table~\ref{tab:recipe_ablations} is an upper bound: the recipe evaluates every tile with no pixel mask, as deployment requires, whereas the oracle keeps only test tiles above a ground-truth mask-coverage threshold; a crown with no tile above it falls back to its highest-coverage tile. Out of $N=756$ crowns this affects $8$, $27$, $95$ and $250$ crown-view images and $3$, $4$, $7$ and $18$ close-ups at thresholds $0.50$, $0.70$, $0.90$ and $1.00$, and none below $0.50$. Close-ups gain and then saturate and crown-view images change much less. \textbf{Decision.} Evaluation stays pixel mask-free. No mask exists at deployment, so this is a ceiling, not a result: a learned coverage estimator might recover part of the close-up gain, but we have none. The mask-free crown-view row is the identical-recipe cell of the scale and pooling blocks of Table~\ref{tab:recipe_ablations}.

\lockc{subsection}{7}\subsection{Optimal Transformer Block Depth for Probing}
\label{sec:bench_block_depth}

The \emph{Probed layer} block of Table~\ref{tab:recipe_ablations} (\texttt{[CLS]}, linear probing only) probes feature representations at intermediate transformer blocks (L4, L6, L8, L10, L12) of DINOv3 ViT-B/16 and shows that species discriminability rises with layer depth, apart from a small dip at L10, and is highest at the final layer (L12). \textbf{Decision.} We use the final-layer \texttt{[CLS]} representation.

\lockc{table}{18}\begin{table}[t]
\centering
\scriptsize
\caption{\textbf{Train-set diagnostics.} Species retained, crowns excluded (no qualifying tile) and share of tiles dropped, by coverage threshold (overlap $0.50$) and by overlap (coverage $0.30$).}
\label{tab:maskcoverage-classdrop}
\vspace{1mm}
\resizebox{\linewidth}{!}{%
\begin{tabular}{@{}lrrrrrr@{}}
\toprule
& \multicolumn{3}{c}{\textbf{Crown-view}} & \multicolumn{3}{c}{\textbf{Close-up}} \\
\cmidrule(lr){2-4}\cmidrule(lr){5-7}
 & Retained & Excluded & Dropped & Retained & Excluded & Dropped \\
\midrule
\multicolumn{7}{@{}l}{\textit{Coverage threshold}} \\
0.10 & 65/65 & 0/1757 & 4.3\% & 65/65 & 1/1757 & 15.8\% \\
0.30 & 65/65 & 3/1757 & 11.0\% & 65/65 & 1/1757 & 20.0\% \\
0.50 & 63/65 & 15/1757 & 22.8\% & 65/65 & 3/1757 & 24.5\% \\
0.70 & 63/65 & 57/1757 & 44.3\% & 65/65 & 7/1757 & 30.6\% \\
0.90 & 62/65 & 257/1757 & 72.2\% & 65/65 & 15/1757 & 41.1\% \\
1.00 & 57/65 & 594/1757 & 84.6\% & 65/65 & 36/1757 & 54.5\% \\
\midrule
\multicolumn{7}{@{}l}{\textit{Tile overlap}} \\
0.00 & 65/65 & 3/1757 & 16.8\% & 65/65 & 2/1757 & 20.1\% \\
0.25 & 65/65 & 3/1757 & 14.1\% & 65/65 & 1/1757 & 20.1\% \\
0.50 & 65/65 & 3/1757 & 11.0\% & 65/65 & 1/1757 & 20.0\% \\
0.75 & 65/65 & 3/1757 & 7.8\% & 65/65 & 1/1757 & 19.9\% \\
\bottomrule
\end{tabular}%
}
\end{table}

\lockc{section}{8}\section{Student and Teacher Losses for Vanilla KD}
\label{app:loss_grid}

We run this grid to justify using balanced softmax (BSM) for both the student and the teacher in the benchmark: it tests whether the long-tail correction matters on the student side, the teacher side, or only when both have it. Table~\ref{tab:loss_grid} crosses the student's cross-entropy term (plain CE or BSM) with the loss the close-up teacher was trained with (CE or BSM) for Vanilla KD on BCI, once with a fine-tuned (FT) close-up teacher and once with a linear-probe (LP) teacher, a frozen DINOv3 backbone with a linear head trained for 50 epochs. All cells use the distillation settings of the benchmark (Table~\ref{tab:bench_hparams}; KD on raw logits) and differ only in the two losses; FT with a BSM student and BSM teacher is the protocol of Table~\ref{tab:benchmark}.

\lockc{table}{19}\begin{table}[t]
\centering\small
\caption{\textbf{Vanilla KD under student and teacher losses on BCI} (CE: cross-entropy; BSM: balanced softmax). Teacher pre-training: FT = fine-tuned, LP = frozen backbone with a linear probe. Test macro-F1 and Tail F1 (\%), mean\std{std} over five seeds. Bold: best in column within a teacher pre-training type.}
\label{tab:loss_grid}
\ShrinkToFit{%
\begin{tabular}{@{}lllcc@{}}
\toprule
\textbf{Teacher pre-training} & \textbf{Student loss} & \textbf{Teacher loss} & mF1 & Tail \\
\midrule
FT & CE & CE & 59.0\std{1.8} & 51.4\std{2.2} \\ 
 & CE & BSM & 60.6\std{1.1} & 53.3\std{1.3} \\  
 & BSM & CE & 58.5\std{2.3} & 50.8\std{2.7} \\  
 & BSM & BSM & \textbf{62.0\std{2.4}} & \textbf{55.2\std{3.0}} \\ 
\midrule
LP & CE & CE & 55.5\std{1.1} & 47.2\std{1.3} \\ 
 & CE & BSM & 58.8\std{2.2} & 51.2\std{2.7} \\  
 & BSM & CE & 56.1\std{0.8} & 47.8\std{1.0} \\  
 & BSM & BSM & \textbf{60.3\std{1.3}} & \textbf{53.2\std{1.7}} \\ 
\bottomrule
\end{tabular}%
}
\end{table}

\twocolumn[{
\lockc{section}{9}\section{Reliability-Weighted Knowledge Distillation}
\label{sec:method}
\vspace{4pt}
\lockc{figure}{7}\centering
\includegraphics[width=0.92\textwidth]{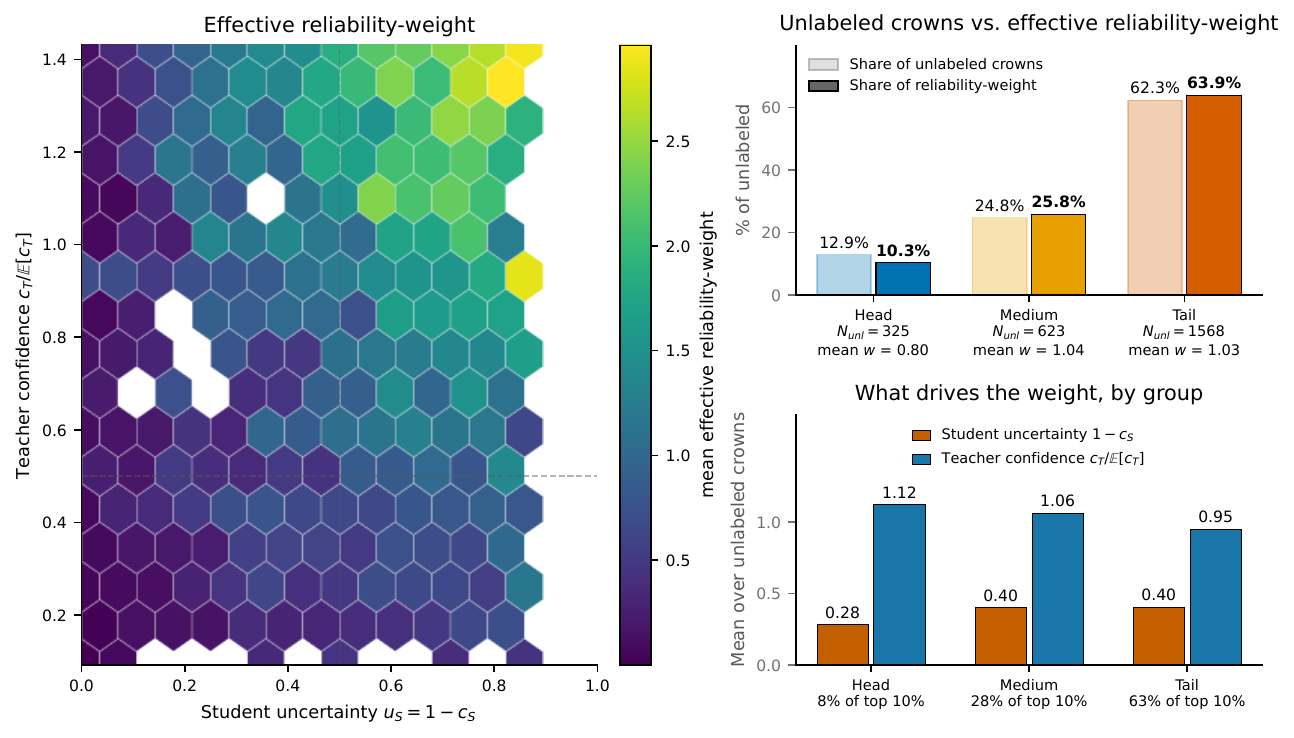}
\captionof{figure}{\textbf{Where the reliability weight goes (BCI unlabeled set, $N=2{,}516$).} \emph{Left:} mean weight $w_i$ of Eq.~\ref{eq:reliability_weight} over student uncertainty $1-c_S$ and normalized teacher confidence $c_T/\bar c_T$; weight is largest for crowns the student is unsure about and the teacher is sure about. The plane is tiled with hexagonal bins (14 across the unit range of $1-c_S$) and each bin is colored by the mean $w_i$ of the crowns that fall in it; bins holding fewer than two crowns are left white, so white marks sparse regions with no estimate, not zero weight. \emph{Top right:} share of unlabeled crowns and share of total weight per group, with each crown assigned to the group of the teacher's predicted species (Head / Medium / Tail: equal-mass thirds of the training set, Section~\ref{sec:htm}). \emph{Bottom right:} mean student uncertainty and teacher confidence per group; the x labels give each group's share of the $10\%$ most-weighted crowns. The unlabeled set is already tail-heavy ($62.3\%$ of crowns are predicted tail), and the weight moves from Head ($12.9\%\rightarrow10.3\%$) to Medium ($24.8\%\rightarrow25.8\%$) and Tail ($62.3\%\rightarrow63.9\%$) crowns: the student is least certain on Medium and Tail crowns, whereas the teacher is about equally confident on all groups.}
\label{fig:reliability_weight_map}

\vspace{6pt}
\lockc{algorithm}{1}\noindent\begin{minipage}{\textwidth}
\small
\hrule\vspace{3pt}
\refstepcounter{algorithm}\label{alg:reliability_weight}%
\noindent\textbf{Algorithm~\thealgorithm}\ \ Reliability-weighted cross-scale distillation
\vspace{1pt}\hrule\vspace{2pt}
\begin{algorithmic}[1]
\Require labeled crowns $\mathcal{D}_L$, unlabeled set $\mathcal{D}_U$, reference crown-view student $f_S$, frozen close-up teacher $f_T$, floor $\phi$ (default $0$), temperature $T$, labeled KD weight $\lambda_L$, unlabeled weight $\lambda_U$
\Statex \textbf{Phase 1: reliability weights (once, before training)}
\For{each unlabeled crown $i\in\mathcal{D}_U$}
  \State $c_S(i)\gets\max_k f_S(x^{\text{low}}_i)_k$ \hfill\Comment{student confidence, reference model}
  \State $c_T(i)\gets\max_k f_T(x^{\text{high}}_i)_k$ \hfill\Comment{teacher confidence}
\EndFor
\State $\tilde w_i\gets\big(1-c_S(i)\big)\,c_T(i)\,/\,\bar c_T$ for all $i\in\mathcal{D}_U$ \hfill\Comment{$\bar c_T$: mean of $c_T$ over $\mathcal{D}_U$}
\State $\hat w_i\gets\max\big(\tilde w_i/\bar{\tilde w},\,\phi\big)$ for all $i\in\mathcal{D}_U$ \hfill\Comment{normalize to mean one, then floor}
\State $w_i\gets\hat w_i/\bar{\hat w}$ for all $i\in\mathcal{D}_U$ \hfill\Comment{renormalize to mean one}
\Statex \textbf{Phase 2: training}
\For{each batch $\mathcal{B}=\mathcal{B}_L\cup\mathcal{B}_U$ drawn uniformly from $\mathcal{D}_L\cup\mathcal{D}_U$}
  \State $\mathrm{CE}\gets\tfrac{1}{|\mathcal{B}_L|}\sum_{i\in\mathcal{B}_L}\mathcal{L}_{\text{BSM}}(z_i,y_i)$ \hfill\Comment{balanced-softmax CE, labeled crowns}
  \State $\mathrm{KD}_L\gets\tfrac{1}{|\mathcal{B}_L|}\sum_{i\in\mathcal{B}_L}\mathcal{L}_{\text{KD}}(z_i,t_i)$ \hfill\Comment{teacher output detached}
  \State $\mathrm{KD}_U\gets\tfrac{1}{|\mathcal{B}_U|}\sum_{j\in\mathcal{B}_U}w_j\,\mathcal{L}_{\text{KD}}(z_j,t_j)$ \hfill\Comment{weight applies to unlabeled crowns only}
  \State $\theta\gets\theta-\eta\,\nabla_\theta\big[\mathrm{CE}+\lambda_L\,\mathrm{KD}_L+\lambda_U\,\mathrm{KD}_U\big]$
\EndFor
\end{algorithmic}
\vspace{1pt}\hrule
\end{minipage}
}]

\lockc{subsection}{1}\subsection{Method}

\paragraph{Reliability weight.} For an unlabeled crown $i$, let $c_S(i)=\max_k f_S(x^{\text{low}}_i)_k$ and $c_T(i)=\max_k f_T(x^{\text{high}}_i)_k$ be the top-class confidences of a fixed reference crown-view student $f_S$ and of the frozen close-up teacher $f_T$ (see Section~\ref{sec:suggested_baseline} for the proportional form). The weight of crown $i$ is
\begin{equation}
\begin{aligned}
  \tilde w_i &= \big(1-c_S(i)\big)\,c_T(i)\,/\,\bar c_T,\\
  \hat w_i &= \max\!\big(\tilde w_i/\bar{\tilde w},\;\phi\big),\\
  w_i &= \hat w_i/\bar{\hat w},
\end{aligned}
\label{eq:reliability_weight}
\end{equation}
where a bar denotes the mean over $\mathcal{D}_U$, so the weights have mean one. The optional floor $\phi$ (default $0$, ablated in Table~\ref{tab:ablation_study}(d)) keeps every unlabeled crown at least a fraction $\phi$ of the average distillation gradient (Algorithm~\ref{alg:reliability_weight}, phase 1).

Figure~\ref{fig:reliability_weight_map} shows where this weight goes. The weight does not single out tail crowns: it down-weights crowns the student already classifies confidently, which are mostly Head species. 

\paragraph{Objective.} Training minimizes Eq.~\eqref{eq:objective} with the unlabeled term of Eq.~\eqref{eq:loss_batch_unlabeled} weighted by $w_j$ (labeled crowns carry no weight), $\lambda_L=1.5$ and $T=2$ from Table~\ref{tab:bench_hparams}, and $\lambda_U=1$.

\lockc{subsection}{2}\subsection{Ablations}
\label{app:ref_ablations}

\begin{figure}[t]
\centering
\includegraphics[width=\linewidth]{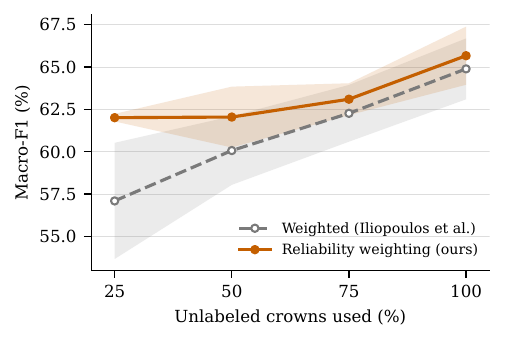}
\caption{\textbf{Reliability-weighting against Weighted~\citep{iliopoulos2022weighted} as the unlabeled set grows.} Test macro-F1 (raw, no logit adjustment) on BCI of the crown-view student when $25$, $50$, $75$ and $100\%$ of the $2{,}516$ unlabeled crowns are used (nested random subsets). Both use Vanilla KD (unlabeled term of weight $1$) from a fine-tuned close-up teacher, and differ only in the per-crown weight of the unlabeled term. Mean over seeds, band $\pm$ one standard deviation. Cross-entropy student and teacher to compare without long tail loss, so the values are not comparable with Table~\ref{tab:benchmark}.}
\label{fig:unlabeled_fraction}
\vspace{8pt}
\small
\begin{tabular}{@{}rccc@{}}
\toprule
Unlabeled used & Weighted~\citep{iliopoulos2022weighted} & Reliability (ours) & $\Delta$ \\
\midrule
$25\%$ & 57.1\std{3.4} & \textbf{62.0}\std{0.2} & $+4.9$ \\
$50\%$ & 60.1\std{2.0} & \textbf{62.0}\std{1.8} & $+2.0$ \\
$75\%$ & 62.3\std{1.7} & \textbf{63.1}\std{0.9} & $+0.8$ \\
$100\%$ & 64.9\std{1.8} & \textbf{65.7}\std{1.7} & $+0.8$ \\
\bottomrule
\end{tabular}
\vspace{4pt}
\lockc{table}{21}\captionof{table}{\textbf{(f)} Test macro-F1 (mean\std{std} over 5 seeds) against the fraction of the unlabeled set used. $\Delta$: reliability weighting minus Weighted \citep{iliopoulos2022weighted}.}
\label{tab:unlabeled_fraction}
\end{figure}

Table~\ref{tab:ablation_study} ablates the design on BCI, one block per decision. The runs use the development protocol with the reference checkpoints named in each block, so they rank design choices but are not comparable with Table~\ref{tab:benchmark}. Most differences are within seed noise (std $0.7$-$2.6$): we read them as directional and keep the simplest setting.
\begin{itemize}[leftmargin=1.3em,itemsep=1pt,topsep=2pt,parsep=0pt]
\item \textbf{(a) Both factors, best together.} The joint product gives the highest macro-F1 and Tail-F1 ($69.7$, $64.4$) against uniform weights ($68.3$, $62.8$); either factor alone already recovers most of it ($69.0$, $69.1$ macro-F1).
\item \textbf{(b) Normalization is not critical.} Normalizing to mean one over $\mathcal{D}_U$ ($69.7$) against raw products ($69.1$) is within seed noise; we normalize.
\item \textbf{(c) Simple student uncertainty is enough.} Predictive entropy ($69.4$) and augmentation consistency ($69.3$) do not improve on the top-class complement $1-c_S$ ($69.7$), so we keep the simplest.
\item \textbf{(d) No floor needed.} Macro-F1 stays within $69.7$-$70.5$ for $\phi\in\{0,0.05,0.1,0.2\}$, highest at $\phi{=}0$, which is our default. Blocks (a)-(c) were run at $\phi{=}0.1$, so their joint product is the $\phi{=}0.1$ row of (d).
\item \textbf{(e) Balanced-softmax references help.} A BSM student and teacher reach $70.5$ macro-F1 against $65.7$ for cross-entropy on both.
\item \textbf{(f) The gain is largest when unlabeled data is scarce, even without long-tail loss} (Fig.~\ref{fig:unlabeled_fraction}, Table~\ref{tab:unlabeled_fraction}).
\end{itemize}

\lockc{figure}{8}

Figure~\ref{fig:unlabeled_fraction} varies the amount of unlabeled data with cross-entropy loss to test the effective transfer when unlabeled data is scarce: reliability weighting is ahead of Weighted at every fraction, by $4.9$, $2.0$, $0.8$ and $0.8$ macro-F1 points from $25$ to $100\%$, so the gap is largest when little unlabeled data is available; only the gap at $25\%$ clearly exceeds the spread of the 5 seeds (Table~\ref{tab:unlabeled_fraction}). With few crowns, each takes a large share of the distillation gradient, so spending it on crowns the student already classifies or the teacher is unsure about costs more, while a larger pool contains enough useful crowns for a cruder weighting to reach them. 

\lockc{table}{22}\begin{table*}[t]
\centering
\caption{\textbf{Ablation study of reliability-weighted cross-scale distillation on BCI} (crown-view student, test set, raw view; mean $\pm$ std over seeds). One block per design decision. (a) Weighting formulation baselines (five seeds). (b) Weight normalization. (c) Alternative student-uncertainty metrics (five seeds). (d) Flooring threshold $\phi$. (e) Which frozen reference checkpoint computes $c_S$ (student confidence) and $c_T$ (teacher confidence) in Algorithm~\ref{alg:reliability_weight}. Bold: best per column within a block. Default settings are marked with \textdagger.}
\label{tab:ablation_study}
\resizebox{\textwidth}{!}{%
\begin{tabular}{llccccc}
\toprule
\textbf{Ablation Axis} & \textbf{Configuration / Variant} & \textbf{Top-1 (\%)} & \textbf{Macro-F1 (\%)} & \textbf{Head (\%)} & \textbf{Medium (\%)} & \textbf{Tail (\%)} \\
\midrule
\multicolumn{7}{l}{\textbf{(a) Weighting Formulation \& Baselines} (BSM student reference $c_S$, BSM teacher $c_T$, $\phi{=}0.1$)} \\
Vanilla KD & Uniform weighting ($w_i = 1.0$) & 82.0\std{0.3} & 68.3\std{0.7} & 94.4\std{0.5} & 85.8\std{1.3} & 62.8\std{1.1} \\
Teacher Reliability Only & $w_i \propto c_T$ &\textbf{83.1}\std{0.7}& 69.0\std{2.6} & 94.3\std{1.3} &\textbf{87.3}\std{1.2}& 63.4\std{3.2} \\
Student Uncertainty Only & $w_i \propto 1 - c_S$ & 82.8\std{1.0} & 69.1\std{0.7} &\textbf{94.6}\std{0.6}& 86.9\std{1.2} & 63.6\std{1.0} \\
Full Joint Product\textdagger & $\mathbf{w_i \propto (1 - c_S) \cdot \tilde{c}_T}$ & 82.8\std{0.7} &\textbf{69.7}\std{1.6}& 93.9\std{0.8} & 87.2\std{0.7} &\textbf{64.4}\std{2.0}\\
\midrule
\multicolumn{7}{l}{\textbf{(b) Weight Normalization} (BSM student, BSM teacher, $\phi{=}0.1$)} \\
Weight Normalization & Unnormalized Raw Product &\textbf{83.3}\std{0.5}&69.1\std{1.5}&\textbf{94.8}\std{0.7}&\textbf{87.5}\std{0.8}&63.4\std{1.9} \\
 & Mean-1 over $\mathcal{D}_U$\textdagger &82.8\std{0.7}&\textbf{69.7}\std{1.6}&93.9\std{0.8}&87.2\std{0.7}&\textbf{64.4}\std{2.0} \\
\midrule
\multicolumn{7}{l}{\textbf{(c) Student Uncertainty Metric Alternatives} (BSM student, BSM teacher, $\phi{=}0.1$)} \\
Max-Probability Complement\textdagger & Top-1 Probability Gap ($1 - c_S$) &82.8\std{0.7}&\textbf{69.7}\std{1.6}&93.9\std{0.8}&87.2\std{0.7}&\textbf{64.4}\std{2.0} \\
Entropy & Normalized Predictive Entropy &\textbf{85.0}\std{1.0}&69.4\std{1.9}&94.9\std{0.2}&\textbf{87.7}\std{1.0}&63.9\std{2.3} \\
Consistency & Augmentation Consistency Disagreement &84.7\std{1.2}&69.3\std{1.2}&\textbf{95.1}\std{0.5}&87.6\std{0.6}&63.6\std{1.5} \\
\midrule
\multicolumn{7}{l}{\textbf{(d) Flooring Threshold $\phi$} (BSM student, BSM teacher)} \\
Flooring Threshold ($\phi$) & $\phi = 0.00$ (No flooring)\textdagger &\textbf{83.4}\std{1.0}&\textbf{70.5}\std{0.8}&94.3\std{0.2}&87.6\std{1.0}&\textbf{65.3}\std{1.0} \\
 & $\phi = 0.05$ &82.8\std{0.8}&70.0\std{1.3}&94.2\std{0.7}&86.4\std{0.3}&64.9\std{1.8} \\
 & $\phi = 0.10$ &82.8\std{0.7}&69.7\std{1.6}&93.9\std{0.8}&87.2\std{0.7}&64.4\std{2.0} \\
 & $\phi = 0.20$ &83.2\std{0.7}&69.9\std{1.2}&\textbf{94.3}\std{0.4}&\textbf{87.6}\std{1.1}&64.5\std{1.3} \\
\midrule
\multicolumn{7}{l}{\textbf{(e) Reference-Checkpoint Pairing for $c_S$/$c_T$} (full-product weight, $\phi{=}0$)} \\
CE $\rightarrow$ CE & &83.9\std{0.7}&65.7\std{1.7}&92.0\std{0.5}&85.2\std{1.1}&59.8\std{2.0} \\
CE $\rightarrow$ BSM & &\textbf{85.2}\std{0.7}&68.0\std{3.7}&\textbf{94.7}\std{0.7}&87.4\std{0.1}&62.1\std{4.8} \\
BSM $\rightarrow$ CE & &84.6\std{0.4}&68.5\std{1.2}&94.6\std{0.4}&86.7\std{1.0}&62.8\std{1.5} \\
BSM $\rightarrow$ BSM & &83.4\std{1.0}&\textbf{70.5}\std{0.8}&94.3\std{0.2}&\textbf{87.6}\std{1.0}&\textbf{65.3}\std{1.0} \\
\bottomrule
\end{tabular}%
}
\end{table*}

\twocolumn[{
\lockc{table}{23}\centering\small
\setlength{\tabcolsep}{4pt}
\captionof{table}{\textbf{Pseudo-labeling with the fixed BSM teacher.} Setup as in Table~\ref{tab:benchmark}, plus BSM cross-entropy on the teacher's hard pseudo-labels of the unlabeled crowns the gate or rule keeps. \emph{Kept}: share of the unlabeled set kept, computed from the teacher alone (not a run result). Bold: best in column. }
\label{tab:pseudo}
\ShrinkToFit{%
\begin{tabular}{@{}llccccccccccccc@{}}
\toprule
 & & \multicolumn{6}{c}{\textbf{BCI}} & \multicolumn{6}{c}{\textbf{TBS}} \\
\cmidrule(lr){3-8}\cmidrule(lr){9-14}
\textbf{Method} & \textbf{Venue} & Kept & Top-1 & mF1 & Head & Med. & Tail & Kept & Top-1 & mF1 & Head & Med. & Tail \\
\midrule
\multicolumn{14}{l}{\textit{Confidence gate $c$ (hard CE)}} \\
$c{=}0$ (no gate)~\citep{lee2013pseudo} & ICML-W 2013 & 100 & 83.8\std{0.5} & 65.8\std{1.3} & 93.8\std{1.0} & 85.3\std{0.7} & 59.7\std{1.6} & 100 & 62.7\std{1.0} & 36.7\std{0.9} & 85.0\std{0.7} & \textbf{61.4\std{2.3}} & 28.9\std{0.8} \\
$c{=}0.7$ &  & 60 & \textbf{84.9\std{0.4}} & 67.8\std{1.2} & \textbf{94.2\std{0.6}} & 87.4\std{0.5} & 61.9\std{1.4} & 31 & \textbf{62.8\std{0.6}} & 35.7\std{1.1} & 83.8\std{0.4} & 60.2\std{1.1} & 28.0\std{1.4} \\
$c{=}0.9$ &  & 51 & 84.6\std{0.6} & 67.6\std{0.8} & 93.5\std{0.9} & \textbf{87.7\std{1.1}} & 61.6\std{0.9} & 21 & 62.3\std{0.7} & 34.6\std{1.0} & 83.9\std{0.8} & 58.4\std{1.1} & 26.9\std{1.1} \\
\midrule
\multicolumn{14}{l}{\textit{Selection rules (base gate $c{=}0.7$)}} \\
FlexMatch~\citep{zhang2021flexmatch} & NeurIPS 2021 & 95 & 83.5\std{0.4} & 65.3\std{1.6} & 93.5\std{0.9} & 85.0\std{0.3} & 59.2\std{2.0} & 95 & 62.4\std{1.2} & 36.9\std{1.3} & \textbf{85.2\std{0.7}} & 60.3\std{2.0} & 29.3\std{1.3} \\
DARP~\citep{kim2020distribution} & NeurIPS 2020 & 50 & 83.1\std{0.6} & 62.9\std{2.6} & 91.0\std{0.4} & 86.5\std{0.5} & 56.1\std{3.2} & 31 & 62.0\std{0.3} & 34.0\std{0.7} & 81.3\std{0.8} & 57.6\std{1.9} & 26.4\std{1.0} \\
CReST~\citep{wei2021crest} & CVPR 2021 & 23 & 84.2\std{0.5} & \textbf{68.1\std{1.2}} & 92.9\std{0.7} & 87.7\std{0.9} & \textbf{62.3\std{1.5}} & 11 & 61.9\std{0.4} & 35.3\std{1.0} & 84.1\std{0.9} & 57.5\std{1.3} & 27.9\std{1.1} \\
\midrule
\multicolumn{14}{l}{\textit{Robust loss, no gate}} \\
Taylor CE~\citep{feng2021can} & IJCAI 2020 & 100 & 83.3\std{0.7} & 66.6\std{1.0} & 93.2\std{1.8} & 84.7\std{0.7} & 60.9\std{1.2} & 100 & 62.0\std{0.3} & \textbf{37.3\std{0.9}} & 84.8\std{0.8} & 61.3\std{3.0} & \textbf{29.8\std{0.8}} \\
\bottomrule
\end{tabular}%
}
\vspace{4mm}
}]
\lockc{section}{10}\section{Pseudo-Labeling Details}
\label{app:pseudo_gate}

\lockc{subsection}{1}\subsection{Training with Pseudo-Labels}
The teacher is fixed, so there is no self-training loop: each pseudo-label (which label, and whether to keep it) is decided once, before the student is trained. The student trains on the labeled crowns as in the labeled benchmark (Vanilla KD with a BSM term). On every unlabeled crown kept,  it also minimizes BSM cross-entropy against the teacher's argmax (dropped crowns contribute nothing), and the class prior stays the labeled-training count. The rows of Table~\ref{tab:benchmark} differ only in which crowns are kept.

\lockc{subsection}{2}\subsection{Selection Rules}
The rows of Table~\ref{tab:pseudo} are the following rules:
\begin{itemize}[leftmargin=*, noitemsep, topsep=2pt]
\item \textbf{Confidence gate} \citep{lee2013pseudo} keeps a crown if the teacher's top-class probability is at least $c\in\{0,0.7,0.9\}$ ($c{=}0$ keeps all); the table row uses the $c$ with the best validation macro-F1 ($c{=}0.7$ on both sites).
\item \textbf{FlexMatch-style thresholds} \citep{zhang2021flexmatch} give classes the teacher is rarely confident about a lower bar (converged form, computed once from the unlabeled set).
\item \textbf{Distribution alignment (DARP)} \citep{kim2020distribution} rescales teacher probabilities until their unlabeled-set mean matches the labeled class prior, then gates.
\item \textbf{Class-rebalanced selection} \citep{yang2020rethinking} keeps confident crowns with a probability that decreases with the labeled frequency of the predicted class (CReST-style, one round, exponent $0.25$ \citep{wei2021crest}).
\item \textbf{Taylor cross-entropy} \citep{feng2021can} instead applies a bounded loss to all unlabeled crowns, with no gate.
\end{itemize}
The three selection rules use the base gate $c{=}0.7$.

\lockc{subsection}{3}\subsection{What the Teacher Keeps}
\begin{table}[t]
\centering\small
\setlength{\tabcolsep}{3pt}
\ShrinkToFit{%
\begin{tabular}{@{}lcccccc@{}}
\toprule
 & \multicolumn{3}{c}{\textbf{BCI}} & \multicolumn{3}{c}{\textbf{TBS}} \\
\cmidrule(lr){2-4}\cmidrule(lr){5-7}
 & Acc & Conf. & Conf$-$Acc & Acc & Conf. & Conf$-$Acc \\
\midrule
Train & 97.7 & 96.6 & $-1.1$ & 98.2 & 95.7 & $-2.5$ \\
Valid & 90.3 & 90.8 & $+0.6$ & 80.0 & 80.9 & $+0.9$ \\
\midrule
Test, all & 88.4 & 90.8 & $+2.4$ & 70.6 & 77.7 & $+7.1$ \\
Test, Head & 94.6 & 94.4 & $-0.2$ & 88.6 & 87.8 & $-0.7$ \\
Test, Medium & 92.6 & 93.2 & $+0.6$ & 79.2 & 84.6 & $+5.4$ \\
Test, Tail & 79.2 & 85.5 & $\mathbf{+6.3}$ & 48.5 & 63.8 & $\mathbf{+15.3}$ \\
\midrule
Unlabeled, all & -- & 71.2 & -- & -- & 47.5 & -- \\
Unlabeled, pred.\ Head & -- & 78.8 & -- & -- & 70.4 & -- \\
Unlabeled, pred.\ Medium & -- & 76.2 & -- & -- & 63.7 & -- \\
Unlabeled, pred.\ Tail & -- & 67.7 & -- & -- & 38.9 & -- \\
\bottomrule
\end{tabular}%
}
\vspace{4pt}
\lockc{table}{20}\captionof{table}{\textbf{Close-up teacher confidence.} Accuracy, mean top-class probability (Conf.) and their difference (Conf$-$Acc, in points; positive means overconfident) of the BSM close-up teacher of Table~\ref{tab:benchmark} (BCI: seed 0; TBS: seed 42; best-validation checkpoint), on the labeled crowns of each split. The unlabeled rows (BCI: 2,516 crowns; TBS: 4,036) have no labels, so only Conf. exists, grouped by the teacher's predicted class.}
\label{tab:teacher_conf}

\end{table}

At $c{=}0.9$ the teacher's top-1 accuracy on the labeled validation crowns rises from $90.3\%$ to $96.7\%$ on BCI, keeping $51\%$ of the unlabeled set, and from $80.0\%$ to $93.2\%$ on TBS, keeping only $21\%$: the weaker TBS teacher leaves far fewer crowns to pseudo-label. Class-wise thresholds keep about $95\%$ on both sites (Table~\ref{tab:pseudo}). Table~\ref{tab:teacher_conf} gives the teacher's accuracy and confidence on each split, which Section~\ref{sec:results} uses to explain the labeled and unlabeled distillation results.

\end{document}